\documentclass[lettersize,journal]{IEEEtran}
\usepackage[T1]{fontenc}
\usepackage[utf8]{inputenc}
\usepackage{amsmath,amssymb,amsfonts,graphicx,booktabs,array,tabularx,multirow}
\usepackage[nocompress]{cite}
\usepackage{microtype}

\usepackage{xcolor}
\usepackage{url}
\usepackage{graphicx}
\usepackage{booktabs}
\usepackage{float}
\usepackage[caption=false,font=footnotesize]{subfig}
\usepackage{bm}
\usepackage[table]{xcolor}
\usepackage{booktabs}
\usepackage{graphicx}

\definecolor{bestred}{RGB}{190,35,45}

\usepackage[hidelinks,breaklinks]
{hyperref}

\newcolumntype{Y}{>{\raggedright\arraybackslash}X}
\newcolumntype{L}[1]{>{\raggedright\arraybackslash}p{#1}}
\graphicspath{{figures/}}

\begin{document}
\bstctlcite{IEEEcontrol}
\title{RingMo-Embedding: Structured Spatiotemporal Representation Learning for Earth Observation}
\author{Di Jiang, Chang Ge, Wanxuan Lu, Yang Tan, Yingyan Hou,
Hongfeng Yu, Wen Hong, Xian Sun%

}
\IEEEtitleabstractindextext{

\begin{abstract}
Geospatial embeddings provide reusable representations for Earth observation (EO), but features effective for surface recognition may be insufficient for predicting surface evolution or reconstructing fine spatial structures. Temporal aggregation may entangle persistent
properties with gradual, recurring, and rapid changes, while spatial compression can weaken boundary and geometric information. Irregular
sampling, missing modalities, and variable observation quality complicate the integration of historical evidence. We present
RingMo-Embedding, a unified Earth-state representation learning framework
with structured temporal learning
and spatial detail preservation. Historical observations are organized
into four complementary states: static, trend, periodic, and fast.
Distinct temporal inductive biases, quality-aware updates, and
future-observation supervision guide state learning from irregular
and incomplete multimodal observations. A spatial detail preservation
module combines multiscale local features with temporal states through
gated fusion and detail-guided upsampling. Together, these mechanisms
yield a dense 128-dimensional embedding at 10~m resolution that preserves
semantic, spatial, and temporal information. 
Compared with 13 visual
and EO foundation models, RingMo-Embedding achieves the best results
on 8 of 15 metrics across classification, segmentation, and
forecasting. It also outperforms OlmoEarth v1.3 on 11 of these metrics.
Masked-region peak signal-to-noise ratio (PSNR) improves by 4.832~dB
over AlphaEarth for 10~m reconstruction and by 6.304~dB over OlmoEarth
for 0.75~m reconstruction. Component ablations and state-specific analyses
further characterize the complementary roles of temporal states and
local spatial information. These results support compact geospatial
embeddings as shared representations for discriminative, predictive,
and generative EO tasks.
\end{abstract}

}
\maketitle
\IEEEdisplaynontitleabstractindextext
\section{Introduction}

\begin{figure*}[!t]
    \centering
    \includegraphics[width=\textwidth]{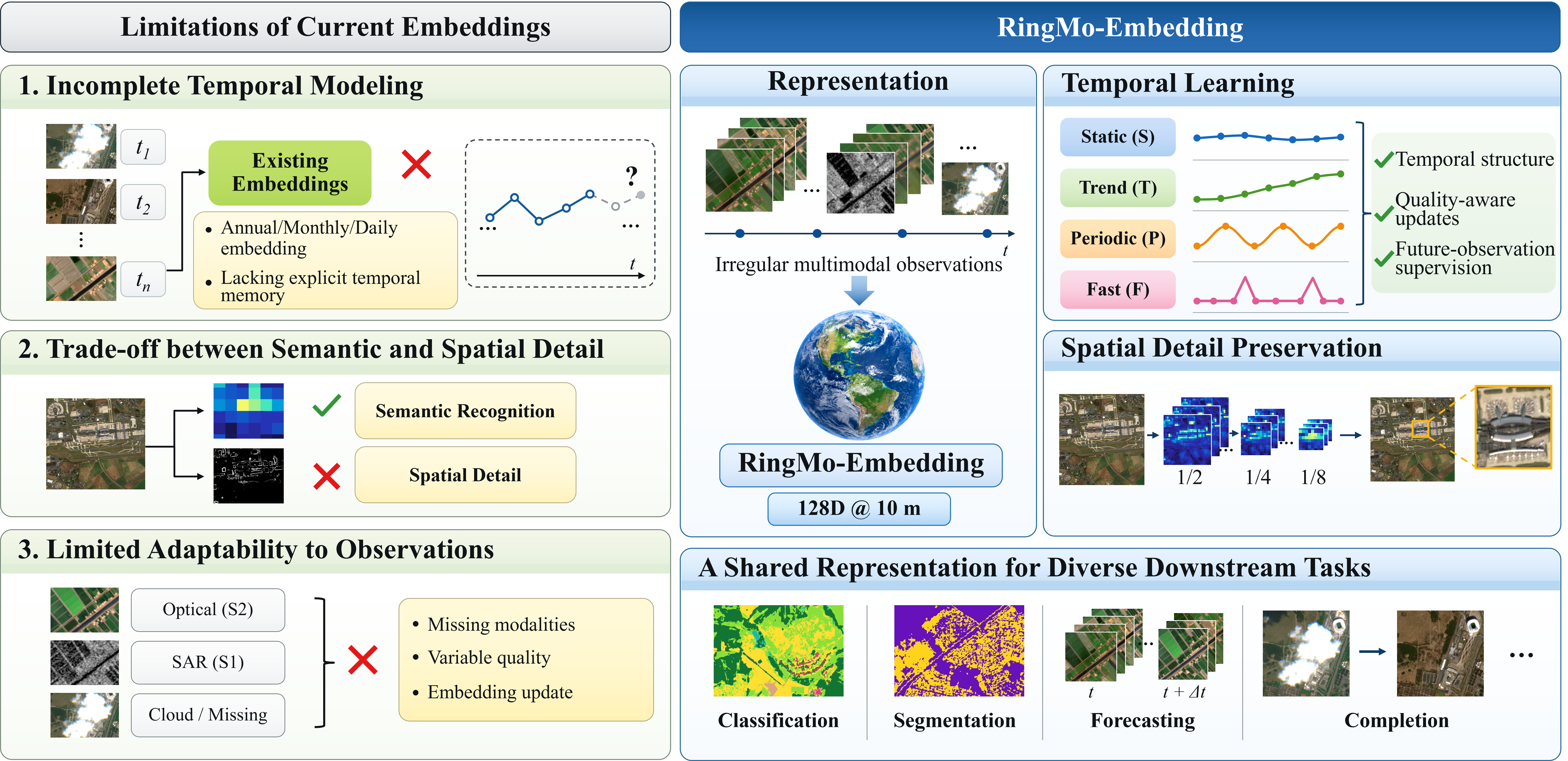}
    \caption{Motivation and overview of RingMo-Embedding.
    Three challenges arise in dynamic and fine-grained Earth observation
    applications: incomplete temporal modeling, limited preservation of
    local spatial details, and limited adaptation to incomplete and
    evolving observations. RingMo-Embedding combines structured temporal
    learning, quality-aware state updates, and future-observation
    supervision with multiscale spatial detail preservation. The resulting
    compact representation supports classification, semantic segmentation,
    future observation forecasting, and image reconstruction.}
    \label{fig:benchmark_overview}
\end{figure*}

\IEEEPARstart{E}arth observation (EO) provides repeated, multimodal
observations of the Earth's surface, supporting land-cover mapping,
agricultural monitoring, and environmental assessment. Conventional
task-specific pipelines typically process raw observations through data
matching, preprocessing, feature extraction, and model inference. Similar
processing steps are therefore repeated across applications, increasing
the cost of using the same observations for different tasks. Geospatial
embeddings address this redundancy by encoding satellite observations into
compact, spatially aligned representations that can be reused across
applications. Downstream models can then perform classification,
segmentation, and other analyses directly on precomputed features. This
representation-based paradigm shares the cost of feature extraction across
tasks and provides a common information foundation for diverse EO
applications.

Recent geospatial foundation models have made this paradigm increasingly
practical. AlphaEarth Foundations (AEF)~\cite{brown2025alphaearth}
integrates spatial, temporal, and measurement contexts from diverse
geospatial observations within a global embedding-field framework. Its
compact annual embeddings support large-scale mapping and monitoring
with limited labeled data. TESSERA~\cite{feng2026tessera} learns pixel-wise
representations from multitemporal Sentinel-1 and Sentinel-2 observations.
Its sparse temporal sampling strategy accommodates irregular acquisition
schedules and missing observations, yielding annual 128-dimensional
embeddings at 10 m resolution. OlmoEarth v1.3~\cite{tseng2026olmoearth}
further emphasizes representation compactness and deployment efficiency.
It combines attention-based aggregation with representation distillation
to derive 64- and 128-dimensional embeddings from multimodal and
multitemporal observations. These advances demonstrate the value of
reusable geospatial embeddings for mapping, classification, and monitoring,
while reducing repeated processing of raw satellite imagery.

Despite this progress, fine-grained spatial reconstruction and prediction
of surface evolution place additional demands on geospatial embeddings.
Compact representations must retain semantic information together with
the spatial structures and temporal dynamics required by downstream tasks.
Irregular sampling, incomplete coverage, and variable observation quality
further complicate the integration of new evidence. As illustrated in
Fig.~\ref{fig:benchmark_overview}, three challenges remain particularly
relevant to these applications.

\noindent\textbf{(1) Incomplete temporal modeling.}
Existing geospatial embeddings commonly aggregate observations within a
predefined temporal window into a compact representation. Such aggregation
captures temporal context but does not necessarily distinguish persistent
surface properties from gradual trends, recurring variations, and rapid
changes. These temporal characteristics may therefore remain entangled,
limiting the representation's ability to explicitly describe surface
evolution. Predictive temporal learning methods, including T-JEPA and
SPEAR-NeXT, explore temporal dependencies in historical
observations~\cite{peng2026tjepa,ranjan2026spear}. Explicitly organizing
complementary temporal characteristics while accommodating irregular
observations nevertheless remains an important challenge.

\noindent\textbf{(2) Limited preservation of local spatial details.}
Feature aggregation, spatial downsampling, and dimensionality reduction
improve compactness but may attenuate object boundaries, geometric
structures, and fine-scale textures. For dense prediction and image
reconstruction, semantic discrimination alone may be insufficient to
recover object shapes and local spatial relationships. These details
matter in heterogeneous landscapes, where semantically similar surfaces
can differ substantially in geometry and spatial
arrangement~\cite{garnot2021panoptic}. Geospatial embeddings therefore need
to preserve local spatial information alongside semantic features to
support these tasks~\cite{tseng2025galileo,jakubik2025terramind,reed2023scalemae}.

\noindent\textbf{(3) Limited adaptation to incomplete and evolving observations.}
Satellite observation histories differ in acquisition intervals, modality
availability, spatial coverage, and data quality. Cloud contamination and
missing modalities further reduce the reliability of historical evidence.
Existing approaches accommodate sparse and irregular observations, but
incorporating new evidence into an evolving representation introduces an
additional challenge. A fixed-period embedding does not inherently specify
how the surface representation should evolve between acquisitions or
respond to observations of varying quality. The representation should
therefore account for observation quality and elapsed time when
integrating new evidence.

Together, these challenges motivate a representation that organizes
temporal information, preserves local spatial structure, and incorporates
observations according to their availability and quality. Surface
processes provide a natural basis for organizing this temporal
information. Over a given period, some surface properties remain relatively
stable, whereas others exhibit gradual trends, recurring variations, or
rapid changes~\cite{verbesselt2010detecting,zhu2014continuous}. For example,
agricultural fields at similar growth stages may share instantaneous
spectral signatures yet follow different subsequent trajectories.
Representing these temporal characteristics as distinct but complementary
components can provide a more informative description of surface
conditions and their evolution.

We propose RingMo-Embedding, a unified Earth-state representation framework
that combines structured temporal learning with spatial detail
preservation for incomplete multimodal observations. The temporal learning
 module organizes historical observations into four complementary
states: Static ($S$), Trend ($T$), Periodic ($P$), and Fast ($F$). These
states capture persistent surface properties, gradual evolution,
recurring variations, and recent changes, respectively. Quality-aware
recurrent updates integrate new observations, while elapsed-time-dependent
state propagation accounts for irregular acquisition intervals.
Future-observation prediction further provides a self-supervised learning
signal for the temporal representation. In parallel, the spatial detail
preservation module integrates multiscale local features with the temporal
states to retain object boundaries, geometric structures, and other
spatial details. The resulting dense 128-dimensional embedding at 10 m
resolution serves as a shared representation for surface recognition,
future observation forecasting, and image reconstruction.

We evaluate RingMo-Embedding on classification, semantic segmentation,
future observation forecasting, and image reconstruction tasks. Across 13
classification and segmentation benchmarks, RingMo-Embedding outperforms
OlmoEarth v1.3 on nine and achieves the best performance among the compared
methods on six. On EarthNet2021, it reduces mean absolute error (MAE) by
55.33\% and 51.40\% relative to Galileo, the best-performing baseline on the in-distribution (IID) and
out-of-distribution (OOD) subsets, respectively. It also improves both
same-resolution and cross-resolution image reconstruction compared with
existing geospatial embeddings. Ablation studies and state-specific
analyses further support the contributions of temporal state organization,
quality-aware observation integration, and spatial detail preservation.

Our main contributions are summarized as follows:

\begin{itemize}
    \item We introduce structured temporal learning that organizes
    historical observations into four complementary states: Static,
    Trend, Periodic, and Fast. The full framework reduces forecasting
    MAE by over 51\% relative to the strongest baseline on EarthNet2021.

    \item We propose spatial detail preservation that fuses multiscale
    local features with temporal states for dense prediction and
    cross-resolution reconstruction. RingMo-Embedding improves
    masked-region PSNR by 4.832~dB over AlphaEarth at 10~m and
    6.304~dB over OlmoEarth at 0.75~m.
    
    \item We develop a quality-aware observation integration strategy
    that combines elapsed-time-dependent state propagation with recurrent
    updates to accommodate irregular and incomplete multimodal
    observations. Future-observation prediction provides self-supervised
    temporal constraints on the learned representation.
    
\end{itemize}
\section{Related Work}
\label{sec:related_work}
\begin{figure*}[!t]
    \centering
    \begingroup
    \def\distfile{figures/figure_dis.png}%
    \setlength{\unitlength}{\dimexpr\textwidth/7967\relax}%
    \begin{picture}(7967,2424)
      \put(0,0){\includegraphics[width=7967\unitlength]{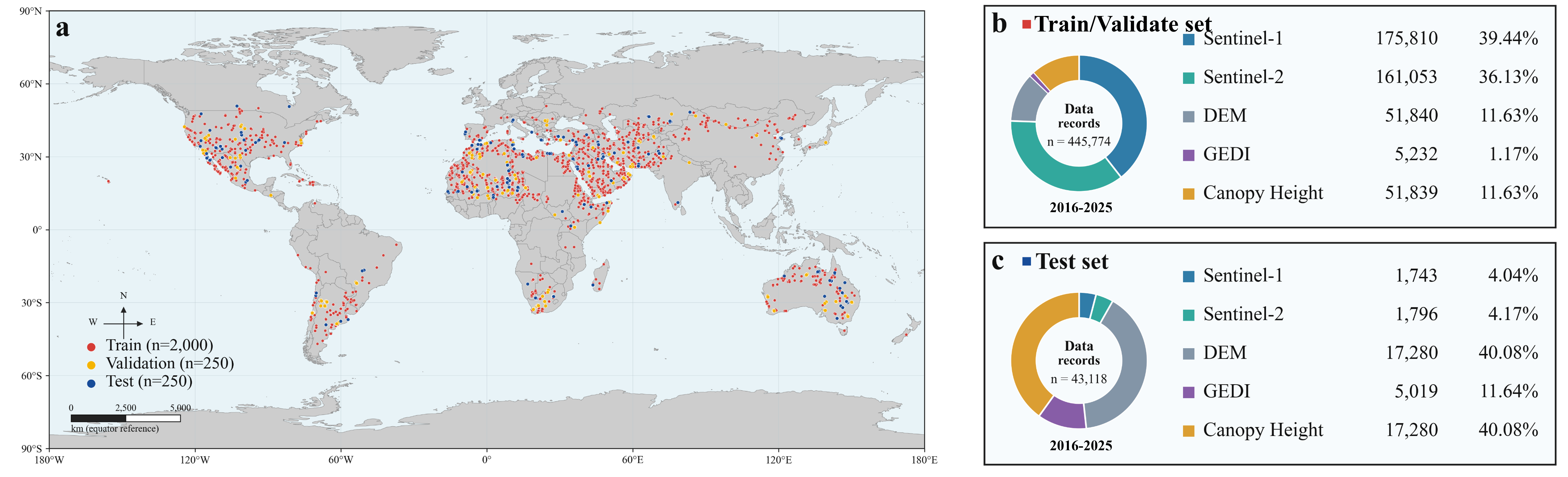}}
      \color[RGB]{247,251,253}
      \put(5248,2238){\rule{925\unitlength}{136\unitlength}}
      \put(5940,1348){\rule{842\unitlength}{984\unitlength}}
      \put(5940,144){\rule{842\unitlength}{984\unitlength}}
      \color{black}
      \put(5255,2264){\resizebox{855\unitlength}{80\unitlength}{\rmfamily\bfseries Train/Validate set}}
      \def\distlegend{\includegraphics[viewport=1302.545 31.418 1474.909 246.109,clip,width=790\unitlength]{\distfile}}%
      \put(6146,1348){\distlegend}
      \put(6146,144){\distlegend}
    \end{picture}%
    \endgroup
    \caption{Geographic distribution and product composition of the multisource temporal dataset. (a) Geographic distribution of the 2,500 regions, partitioned into 2,000 training, 250 validation, and 250 test regions. (b, c) Distribution of indexed records across the five product families in the combined training
and validation partitions and the test partition,
respectively.}
    \label{fig:data}
\end{figure*}

\subsection{Multimodal and Multiscale EO Foundation Models}

Large-scale self-supervised learning has advanced the development of transferable visual representations~\cite{vision_survey}. In EO, masked modeling and contrastive learning have been extended to accommodate multispectral, multitemporal, and radar--optical observations, as exemplified by SatMAE, CROMA, and Prithvi 2.0~\cite{satmae,croma,prithvi}. To address cross-sensor heterogeneity, AnySat, DOFA, and Copernicus-FM incorporate resolution-, modality-, or sensor-aware encoding mechanisms~\cite{anysat,dofa,copernicusfm}. More recent approaches, including OlmoEarth and TerraMind, exploit latent masked modeling and cross-modal generative learning to improve the transferability of multimodal representations~\cite{olmoearth,olmov12,jakubik2025terramind}.

Alongside multimodal integration, preserving spatial information across scales is important for supporting tasks with different spatial requirements. Scale-MAE incorporates spatial scale into masked representation learning, while Galileo learns complementary global and local features through structured masking and multilevel prediction targets~\cite{reed2023scalemae,tseng2025galileo}. TerraMind further exploits token- and pixel-level relationships to support multimodal understanding and generation~\cite{jakubik2025terramind}. Building on these advances, RingMo-Embedding integrates multiscale local features with temporally structured representations through gated fusion and detail-guided upsampling, preserving spatial detail within the reusable embedding itself.

\subsection{Temporal Representation Learning}

Temporal representation learning seeks to retain information from historical observations within compact geospatial embeddings. Presto and TESSERA learn representations from satellite time series through temporal encoding and aggregation, with TESSERA v2 further exploring scalable and compact embedding construction~\cite{presto,feng2026tessera,tesserav2}. AlphaEarth Foundations extends this paradigm to multisource embedding fields through time-conditioned decoding, distinguishing the observation support period from the valid period represented by an embedding~\cite{brown2025alphaearth}. These approaches provide reusable representations that capture information across acquisition times and observation sources.

Recent studies have introduced predictive supervision to encourage the learning of temporal dependencies beyond retrospective aggregation. T-JEPA models latent transitions conditioned on elapsed time, while SPEAR-NeXT learns future latent trajectories across multiple prediction horizons~\cite{peng2026tjepa,ranjan2026spear}. Complementary to these predictive learning approaches, RingMo-Embedding explicitly organizes historical information into four temporal states with distinct evolution mechanisms and jointly optimizes them through future-observation prediction.

\subsection{Irregular-Time Modeling and Structured Representations}

Irregularly sampled observations have motivated temporal modeling approaches that explicitly account for elapsed time and missing information. GRU-D incorporates missingness and temporal decay into recurrent updates, while latent ordinary differential equations and neural controlled differential equations model continuous-time dynamics between observations~\cite{grud,latentode,neuralcde}. These approaches provide mechanisms for integrating historical evidence without assuming regular observation intervals.

A related line of research introduces structural inductive biases to organize heterogeneous information within learned representations. Multimodal representation decomposition, such as DeCUR, distinguishes shared and modality-specific information~\cite{decur}. In satellite time-series analysis, trend, seasonal, and residual components have been used to characterize different patterns of surface evolution~\cite{verbesselt2010detecting,zhu2014continuous}. These studies motivate the organization of historical EO features according to their temporal characteristics.

RingMo-Embedding combines these perspectives by assigning distinct transition mechanisms to static, trend, periodic, and fast states. The recurrent states propagate according to elapsed time and incorporate new evidence through gates conditioned on observation quality, temporal intervals, feature deviations, and historical support. Transient deviations are estimated relative to quality-weighted historical features from the same sensor, while periodic information is modeled through observation-supported harmonic estimation. The resulting state components provide complementary temporal information for unified geospatial representation learning.

\section{Dataset}
\label{sec:dataset}

To support unified Earth-state representation learning
from incomplete observations, we construct WRM2500,
a global, multisource, multitemporal EO dataset.
As shown in Fig.~\ref{fig:data}, the dataset contains 488,892 indexed product
records across 2,500 geographic regions worldwide,
with an observation archive spanning 2016--2025. These regions are distributed
across continents and encompass diverse geographic
settings and land-cover types, including croplands,
forests, water bodies, and urban areas.
Observations are indexed at monthly intervals, with
twelve reference months per region for each fully
covered calendar year. This temporal organization
captures seasonal variability and provides a basis
for modeling interannual surface evolution.

\begin{table}[!t]
\centering
\caption{Overview of data sources and their characteristics
in WRM2500.}
\label{tab:inventory}

\footnotesize
\setlength{\tabcolsep}{3pt}
\renewcommand{\arraystretch}{1.15}

\begin{tabularx}{\columnwidth}{
@{}ll>{\raggedright\arraybackslash}Xl@{}}

\toprule
Type & Source & Variables & Spatial scale \\
\midrule

\multirow{2}{*}{Satellite}
& Sentinel-1 & VV, VH & 10\,m \\
& Sentinel-2 & 12 spectral bands & 10--60\,m \\

\midrule

\multirow{3}{*}{Auxiliary}
& Copernicus DEM
& Surface elevation
& 30\,m \\

& Canopy Height
& Canopy height and uncertainty
& 10\,m \\

& GEDI
& RH98, RH100, elevation
& $\sim$25\,m \\

\bottomrule
\end{tabularx}
\end{table}

\subsection{Multisource Data Composition}

As summarized in Table~\ref{tab:inventory}, WRM2500
comprises five product families, including two satellite
observation streams and three auxiliary geospatial
products.

Sentinel-1 provides dual-polarization synthetic
aperture radar (SAR) observations (VV and VH),
which characterize surface scattering properties
under diverse observation conditions
\cite{torres2012sentinel1}.
Sentinel-2 Level-2A (L2A) provides surface reflectance
measurements in twelve spectral bands at spatial
resolutions of 10, 20, and 60\,m
\cite{drusch2012sentinel2,s2products}.
Together, these complementary radar and optical
observations provide the primary inputs for learning
surface semantics, spatial structure, and temporal
dynamics.

The auxiliary geospatial products provide complementary
information on the physical and vertical structure of
the Earth's surface.
Copernicus DEM provides surface elevation at 30\,m
spatial resolution \cite{copernicusdem}.
The canopy-height product provides spatially continuous
estimates of vegetation height at 10\,m resolution
\cite{lang2023canopy}.
The Global Ecosystem Dynamics Investigation (GEDI)
provides footprint-level elevation and relative height
measurements, characterizing terrain and vertical
vegetation structure at an approximate footprint
diameter of 25\,m \cite{dubayah2020gedi}.
These auxiliary products provide reference measurements
of surface physical attributes for representation
learning and evaluation.

\subsection{Spatiotemporal Alignment and Quality Control}

To accommodate differences in acquisition schedules,
spatial resolution, and product availability, we
associate observations using a common geographic
anchor and reference month. For each month, a
quality-screened Sentinel-2 L2A image serves as
the temporal reference. Sentinel-1 observations are
matched within $\pm30$ days of the reference
acquisition. Copernicus DEM and canopy-height products
are associated with each geographic anchor according
to their spatial coverage. Selected GEDI measurements
are associated with the corresponding regions while
retaining their acquisition timestamps and footprint
locations.

Spatial correspondence is established by transforming
the geographic extent of each anchor into the
coordinate system of each source product and
extracting the corresponding data.
We preserve their native
grids, value encodings, and spatial support.
This distinction is particularly important for
elevation products and sparse footprint-based GEDI
measurements.

Product-specific quality controls are applied to
screen cloud and shadow contamination in optical
imagery, assess valid SAR coverage, identify invalid
auxiliary measurements, and filter unreliable GEDI
observations.

\subsection{Observation Incompleteness and Data Partitioning}

Although the dataset follows a regular monthly
indexing scheme, the underlying observations remain
asynchronous and incomplete. We therefore retain
actual acquisition times, quality indicators,
source identifiers, and records of missing data.
Validity and area-of-interest masks further
distinguish valid measurements from invalid or
spatially uncovered locations.
This organization establishes a common spatiotemporal
reference without imposing artificial completeness
on the underlying observations.

For training and evaluation, we partition the
2,500 regions into geographically disjoint training,
validation, and test sets containing 2,000, 250,
and 250 regions, respectively.
All monthly observations and associated auxiliary
products from a given region are assigned exclusively
to the same partition, preventing cross-partition
sharing of observation histories from that region.

During representation pretraining, historical
Sentinel-1 and Sentinel-2 observations serve as
encoder inputs, while their future observations
provide self-supervised prediction targets.
Selected auxiliary products provide additional
supervision on surface physical attributes.
The auxiliary products are not used as encoder
inputs, thereby avoiding additional input
dependencies during embedding extraction.
\section{Method}
\label{sec:method}

\begin{figure*}[!t]
\centering
\includegraphics[width=\textwidth]{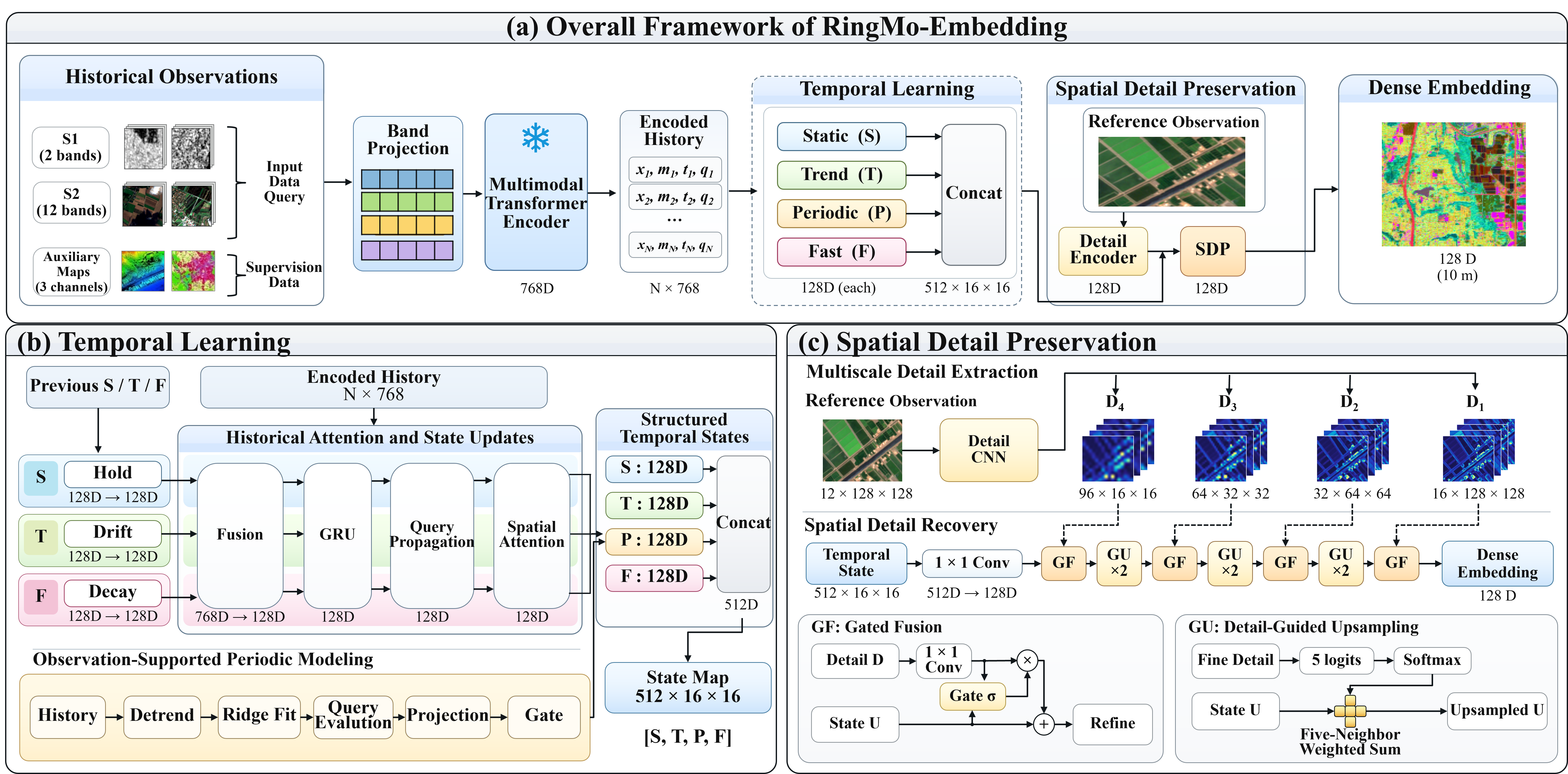}
\caption{Overall architecture of RingMo-Embedding.
(a) The overall framework integrates incomplete multimodal
observations into a dense 128-dimensional geospatial
embedding at 10 m spatial resolution.
(b) Structured temporal learning organizes historical
information into four complementary temporal states
through time-aware state transitions, historical attention,
and observation-supported periodic modeling.
(c) Spatial detail preservation progressively integrates
multiscale local features with temporal states through
gated fusion and detail-guided upsampling.}
\label{fig:overview}
\end{figure*}

\subsection{Overview}
\label{sec:overview}

RingMo-Embedding learns a unified Earth-state representation from multimodal observations into a dense 128-dimensional geospatial embedding at 10 m spatial resolution. As illustrated in Fig.~\ref{fig:overview}(a), the framework consists of a multimodal feature encoder, a structured temporal learning (TL) module, and a spatial detail preservation (SDP) module. The multimodal feature encoder maps heterogeneous historical observations into a shared feature space, providing a common feature basis for Earth-state representation learning. Motivated by the diverse temporal dynamics of surface evolution, TL organizes historical information into four complementary states: static, trend, periodic, and fast. SDP extracts multiscale local features from a reference observation and progressively integrates them with the temporal states through gated fusion and detail-guided upsampling. This process mitigates the potential loss of spatial information during feature encoding and temporal aggregation, enhancing the representation of object geometry, boundaries, and local spatial organization. 

Let $t_q$ denote the query time and $p$ a spatial cell on the encoder grid. The available observation history is defined as
\begin{equation}
\begin{aligned}
\mathcal H_p(t_q)=\{&(X_i,m_i,t_i,q_i(p)):\\
 &t_q-L\leq t_i\leq t_q,\ q_i(p)>0\}
\end{aligned}
\label{eq:legal_history}
\end{equation}
where $X_i$ is an observation acquired by sensor $m_i$ at time $t_i$, $q_i(p)\in[0,1]$ denotes its local validity and quality weight, and $L$ is the maximum lookback period. Although our dataset is indexed monthly, the model operates on actual acquisition times and available observations rather than assuming a complete, regularly sampled sequence.

Denoting the observation encoder, temporal learning
module, and spatial detail preservation module by
$\mathcal E_\theta$, $\mathcal M_\phi$, and
$\mathcal D_\omega$, respectively, we formulate
the representation learning process as

\begin{equation}
\begin{aligned}
\mathcal X(t_q)
&=\mathcal E_\theta(\mathcal H(t_q)),\\
\mathbf Z(t_q)
&=\mathcal M_\phi(\mathcal X(t_q)),\\
\mathbf E(t_q)
&=\mathcal D_\omega\bigl(
\mathbf Z(t_q),\mathbf R(t_q)
\bigr).
\end{aligned}
\label{eq:framework}
\end{equation}

Here, $\mathcal H(t_q)$ denotes the collection
of local observation histories over the region,
and $\mathbf R(t_q)$ is the most recent valid
Sentinel-2 reference image available within the
historical window at $t_q$. The intermediate
state map $\mathbf Z(t_q)$ summarizes historical
information on a coarse spatial grid, whereas
$\mathbf E(t_q)$ represents the final dense
geospatial embedding. The spatial module is an
integral component of representation learning
and is jointly optimized with TL through future
observation prediction and direct auxiliary
map supervision.

\subsection{Feature Encoding}
\label{sec:feature_encoding}

The model adopts a pretrained multimodal vision Transformer~\cite{olmoearth} to encode heterogeneous inputs into a shared feature space. Modality-specific projections map inputs with different channel configurations to a common token dimension. Learnable modality embeddings preserve information about the observation source, allowing the encoder to distinguish inputs from different modalities. The encoder consists of 12 Vision Transformer (ViT) blocks with 12 attention heads per block and a hidden dimension of 768. These blocks capture contextual relationships among tokens and extract high-level surface features through self-attention and feed-forward transformations.

Given an input observation $\mathbf X_i$, the encoder produces a feature map:
\begin{equation}
\mathbf X_i^{\mathrm{enc}}=\mathcal E_\theta(\mathbf X_i;m_i,t_i,\mathbf M_i),
\label{eq:feature_encoding}
\end{equation}
where $m_i$, $t_i$, and $\mathbf M_i$ denote the modality identity, observation timestamp, and input validity mask, respectively. The encoded feature at spatial cell $p$ is $\mathbf x_i(p)\in\mathbb R^{D_e}$, with $D_e=768$. We freeze the encoder parameters $\theta$ during representation pretraining to retain the pretrained feature extraction capability.

We retain valid observations in chronological order:
\begin{equation}
\mathcal X_p(t_q)=\bigl\{(\mathbf x_i(p),m_i,t_i,q_i(p))\bigr\}_{i=1}^{N_p},
\label{eq:encoded_history}
\end{equation}
where $N_p$ is the number of valid observations within the lookback window. Each observation retains its timestamp, modality identity, and quality weight for subsequent state propagation and updates. Missing observations are excluded from the sequence rather than replaced with artificial features. We omit the spatial index $p$ in the following temporal equations for clarity.

\subsection{Temporal Learning}
\label{sec:temporal_memory}


\subsubsection{Structured Temporal States}

As illustrated in Fig.~\ref{fig:overview}(b), we maintain four complementary state components with distinct temporal inductive biases: static ($S$), trend ($T$), periodic ($P$), and fast ($F$).  The $S$ preserves persistent surface properties, the $T$ models gradual evolution, the $P$ captures recurring variations, and the fast state $F$ emphasizes recent departures from historical conditions. These states are designed to retain complementary information about surface evolution.

Let $\mathbf h_b(t_q)\in\mathbb R^d$ denote the state vector of branch $b\in\{S,T,P,F\}$ at query time $t_q$ for a given coarse spatial cell, where $d=128$ is the state dimension. The local intermediate representation is obtained by concatenating the four state vectors:

\begin{equation}
\begin{aligned}
\mathbf z(t_q)={}&[\mathbf h_S(t_q);
\mathbf h_T(t_q);\\
&\quad\mathbf h_P(t_q);
\mathbf h_F(t_q)]\in\mathbb R^{4d},
\end{aligned}
\label{eq:structured_state}
\end{equation}
where $[\cdot;\cdot]$ denotes channel-wise
concatenation and $4d=512$. Collecting the local
state vectors over all coarse spatial cells
yields the intermediate temporal state map
$\mathbf Z(t_q)\in\mathbb R^{512\times H_c\times W_c}$.
Each branch follows a state-specific modeling
mechanism to account for the different temporal
characteristics of surface evolution.

\subsubsection{Time-Aware State Transitions}

Surface states continue to evolve between successive observations. To account for irregular observation intervals, we propagate the existing states according to the elapsed time before incorporating new observations. Let $\Delta_i=t_i-t_{i-1}$ denote the interval in days between successive valid update times. For each recurrent branch $b\in\{S,T,F\}$, $\mathbf h_{b,i-1}$ denotes the previously updated state, and $\mathbf h_{b,i}^{-}$ denotes the propagated state before the current observation is incorporated. The state transitions are defined as

\begin{equation}
\begin{aligned}
\mathbf h_{S,i}^{-}&=\mathbf h_{S,i-1},\\
\mathbf h_{T,i}^{-}&=\mathbf h_{T,i-1}+\frac{\Delta_i}{365.25}
\tanh(\mathbf W_T\mathbf h_{T,i-1}),\\
\mathbf h_{F,i}^{-}&=\exp(-\Delta_i/\tau_F)\mathbf h_{F,i-1},
\end{aligned}
\label{eq:state_prior}
\end{equation}
where $\mathbf W_T\in\mathbb R^{d\times d}$ is a learnable transition matrix, 365.25 days is the time normalization constant for the trend transition, and $\tau_F=30$ days is the decay constant of the fast state. The static state remains unchanged between observations, preserving persistent information. The trend state evolves through a learnable drift that depends on the elapsed time. The fast state gradually attenuates previously encoded deviations through exponential decay. All three states can be updated when new valid observations become available.

The fast state is intended to capture recent surface changes rather than differences in sensor-specific responses. We therefore compute observation residuals relative to historical features from the same sensor. Let $\mathcal J_{m_i,<i}$ denote the set of valid preceding observations from sensor $m_i$ within the historical window, and let $\bar{\mathbf x}_{m_i,<i}$ denote their quality-weighted feature mean. For a nonempty reference history, the residual is computed as

\begin{equation}
\begin{aligned}
\bar{\mathbf x}_{m_i,<i}&=
\frac{\sum_{j\in\mathcal J_{m_i,<i}}q_j\mathbf x_j}
{\sum_{j\in\mathcal J_{m_i,<i}}q_j},\\
\mathbf r_i&=\mathbf x_i-\bar{\mathbf x}_{m_i,<i},
\end{aligned}
\label{eq:innovation}
\end{equation}
where $\mathbf x_i$ and $\mathbf x_j$ are the current and historical encoded observation features, respectively, and $q_j$ is the quality weight of historical observation $j$. The residual $\mathbf r_i\in\mathbb R^{D_e}$ measures the departure of the current observation from its same-sensor historical reference. The static and trend branches receive the encoded observation $\mathbf x_i$, whereas the fast branch receives the residual $\mathbf r_i$. The fast state is updated only when sufficient same-sensor history is available.
\subsubsection{Historical Attention and State Updates}

The propagated state summarizes previously accumulated information, but it may not retain all historical observations relevant to the current update. We use state-conditioned temporal attention to retrieve additional historical information. For branch $b\in\{S,T,F\}$ and attention head $a$, the propagated state $\mathbf h_{b,i}^{-}$ is projected to a query $\mathbf Q_i^{(a)}$. Valid preceding observation features are projected to keys $\mathbf K_j^{(a)}$ and values $\mathbf V_j^{(a)}$. The branch index is omitted from these projections for clarity.

Let $d_h$ denote the attention head dimension and $\mathcal J$ a nonempty set of valid preceding observations within the selected sensor group and historical window. The attention bias $b_{ij}^{(a)}$ incorporates temporal offsets, annual phase, sensor identity, and observation quality to account for differences in observation conditions. The matching score $e_{ij}^{(a)}$ and quality-weighted attention coefficient $\alpha_{ij}^{(a)}$ are computed as

\begin{equation}
\begin{aligned}
e_{ij}^{(a)}&=\operatorname{clip}\!\left(
\frac{(\mathbf Q_i^{(a)})^\top\mathbf K_j^{(a)}}{\sqrt{d_h}}
+b_{ij}^{(a)},\,-12,\,12\right),\\
\alpha_{ij}^{(a)}&=\frac{q_j\exp(e_{ij}^{(a)})}
{\sum_{\ell\in\mathcal J}q_\ell\exp(e_{i\ell}^{(a)})}.
\end{aligned}
\label{eq:history_attention}
\end{equation}

Here, $\operatorname{clip}(s,l,u)$ constrains the scalar score $s$ to the interval $[l,u]$. Clipping bounds the attention logits, while the quality weight $q_j$ reduces the relative contribution of less reliable historical observations. To prevent frequently sampled sensors from dominating the retrieved information, attention is computed separately for each available sensor and historical window. We use four attention heads and two historical windows of 90 and 180 days within the 365-day lookback period. The resulting contexts are averaged, projected through a zero-initialized output layer, and added to the base historical context to obtain the branch-specific context vector $\mathbf c_{b,i}\in\mathbb R^d$.

The recurrent state update combines three sources of information: the propagated state, the current observation, and the retrieved historical context. Let $\mathbf v_{b,i}\in\mathbb R^d$ denote the branch-specific observation feature obtained by mapping $\mathbf x_i$ for the static and trend branches, or $\mathbf r_i$ for the fast branch, to the state dimension and incorporating temporal metadata. A gated recurrent unit (GRU) integrates this feature with the historical context $\mathbf c_{b,i}$ and the propagated state $\mathbf h_{b,i}^{-}$ to produce a candidate state $\widetilde{\mathbf h}_{b,i}\in\mathbb R^d$.

Not all observations provide equally reliable evidence for state updates. We introduce a quality-aware gating function $\mathcal G_b$ that determines how much new information is incorporated into each state channel. The gate receives the propagated state $\mathbf h_{b,i}^{-}$, current observation quality $q_i$, elapsed time $\Delta_i$, residual magnitude $\|\mathbf r_i\|_2$, historical observation support $n_i$, temporal phase $\varphi_i$, and sensor identity $m_i$. The resulting channel-wise update weight is denoted by $\mathbf g_{b,i}\in[0,1]^d$. The state update is formulated as

\begin{equation}
\begin{aligned}
\widetilde{\mathbf h}_{b,i}&=\operatorname{GRU}_b
(\mathbf v_{b,i}+\mathbf c_{b,i},\mathbf h_{b,i}^{-}),\\
\mathbf g_{b,i}&=\mathcal G_b(\mathbf h_{b,i}^{-},q_i,\Delta_i,
\|\mathbf r_i\|_2,n_i,\varphi_i,m_i),\\
\mathbf h_{b,i}&=(1-\mathbf g_{b,i})\odot\mathbf h_{b,i}^{-}
+\mathbf g_{b,i}\odot\widetilde{\mathbf h}_{b,i},
\end{aligned}
\label{eq:state_update}
\end{equation}
where $\operatorname{GRU}_b$ denotes the branch-specific recurrent unit and $\odot$ denotes element-wise multiplication. The update gate balances the retention of the propagated state against the incorporation of the candidate state. A smaller gate value retains more of the propagated state, while a larger value incorporates more newly available information.

Invalid observations are excluded from recurrent updates. Observations sharing the same timestamp are processed from a common propagated state, and their updates are combined according to observation quality. To construct the representation at query time $t_q$, we propagate the last updated states to $t_q$ using Eq.~\eqref{eq:state_prior}. Local residual spatial attention over $4\times4$ neighborhoods is then applied separately to the static, trend, and fast state maps to incorporate neighboring spatial information.

\subsubsection{Observation-Supported Periodic Modeling}

The periodic state captures recurring surface variations through harmonic regression on valid, high-quality features. We use a reference period of $T_P=90$ days to model intermediate-timescale oscillations within the available monthly observation history. The harmonic basis $\boldsymbol\beta(t)\in\mathbb R^2$ at time $t$, measured in days relative to a common temporal origin, is defined as

\begin{equation}
\boldsymbol\beta(t)=\bigl[\sin(2\pi t/T_P),\,\cos(2\pi t/T_P)\bigr]^\top.
\label{eq:harmonic_basis}
\end{equation}

Given the monthly organization of the pretraining data and the limited observation history, the 90-day reference period introduces an intermediate-timescale oscillatory inductive bias. It is not intended to represent a universal periodicity of surface processes.

To reduce the influence of persistent properties and gradual trends on periodic modeling, we remove constant and linear components from both the observation features and the harmonic basis through weighted regression. For $n$ valid observations, let $\widetilde{\mathbf X}\in\mathbb R^{n\times D_e}$ denote the detrended feature matrix and $\widetilde{\boldsymbol\Phi}\in\mathbb R^{n\times2}$ the corresponding detrended harmonic design matrix. The harmonic basis is evaluated at the timestamps of the available observations. We estimate the harmonic coefficients using quality-weighted ridge regression, with $\mathbf W=\operatorname{diag}(q_1,\ldots,q_n)$ denoting the diagonal observation-quality matrix, $\lambda_r$ the ridge regularization coefficient, and $\mathbf I_2$ the $2\times2$ identity matrix. The harmonic coefficient matrix $\mathbf B\in\mathbb R^{2\times D_e}$ is given by

\begin{equation}
\begin{aligned}
\mathbf B={}&\bigl(\widetilde{\boldsymbol\Phi}^\top\mathbf W\widetilde{\boldsymbol\Phi}
+\lambda_r\operatorname{tr}(\mathbf W)\mathbf I_2\bigr)^{-1}\cdot\widetilde{\boldsymbol\Phi}^\top\mathbf W\widetilde{\mathbf X},
\end{aligned}
\label{eq:periodic_coeff}
\end{equation}
where $\operatorname{tr}(\cdot)$ denotes the matrix trace. Quality weighting accounts for differences in observation reliability, while ridge regularization stabilizes coefficient estimation under limited observation support.

The periodic feature at query time $t_q$ is obtained by evaluating the estimated harmonic coefficients using $\boldsymbol\beta(t_q)$. A learnable projection $\mathbf W_P\in\mathbb R^{d\times D_e}$ maps the resulting $D_e$-dimensional feature to the state dimension. Since reliable harmonic fitting requires sufficient temporal evidence, we introduce a binary observation-support gate $\gamma_P\in\{0,1\}$. The gate is determined by observation quality, the number of distinct observation dates, temporal coverage, and the conditioning of the harmonic design matrix. The periodic state is defined as

\begin{equation}
\mathbf h_P(t_q)=\gamma_P\tanh\!\left(\mathbf W_P\mathbf B^\top\boldsymbol\beta(t_q)\right).
\label{eq:periodic_state}
\end{equation}

The gate is set to one when the observation-support conditions are satisfied and zero otherwise. This prevents the periodic branch from introducing unsupported oscillatory information. The four state maps evaluated at $t_q$ are concatenated according to Eq.~\eqref{eq:structured_state}, yielding the 512-channel intermediate temporal state map $\mathbf Z(t_q)$ for subsequent spatial detail preservation.

\subsection{Spatial Detail Preservation}
\label{sec:spatial_detail}

The structured temporal state captures historical surface dynamics on a coarse spatial grid, where fine-scale geometric structures and local boundaries may be poorly resolved. To preserve this spatial information, we introduce the spatial detail preservation (SDP) module, as illustrated in Fig.~\ref{fig:overview}(c). SDP extracts multiscale spatial features from a reference observation and progressively integrates them into the temporal state through gated fusion and detail-guided upsampling. 

\subsubsection{Multiscale Detail Extraction}

For each query time $t_q$, we select the most recent valid Sentinel-2 image $\mathbf R(t_q)\in\mathbb R^{12\times H\times W}$ from the permitted historical window, with no acquisition later than $t_q$. The reference image can be updated as new valid observations become available. For forecasting, reference selection follows the same temporal cutoff as the construction of historical states. Here, $H$ and $W$ denote the spatial dimensions of the reference image.

A lightweight convolutional detail encoder $\mathcal E_{\mathrm{detail}}$, which forms part of SDP, extracts four feature maps at different spatial scales:

\begin{equation}
(\mathbf D_1,\mathbf D_2,\mathbf D_3,\mathbf D_4)=\mathcal E_{\mathrm{detail}}(\mathbf R(t_q)).
\label{eq:detail_extraction}
\end{equation}

At scale $\ell$, the feature map is $\mathbf D_\ell\in\mathbb R^{C_\ell\times H_\ell\times W_\ell}$, where $H_\ell=H/2^{\ell-1}$, $W_\ell=W/2^{\ell-1}$, and $(C_1,C_2,C_3,C_4)=(16,32,64,96)$. Thus, the four feature maps correspond to full, half, quarter, and one-eighth spatial resolution, respectively. The coarse temporal state grid has dimensions $H_c=H/8$ and $W_c=W/8$, matching the spatial resolution of $\mathbf D_4$. Fine-scale features retain local appearance and geometric details, while coarser features provide spatial context for fusion with the temporal representation.

\subsubsection{Gated Feature Fusion}

Gated fusion (GF) integrates multiscale spatial details into the temporal representation through a gated residual connection. The 512-channel intermediate temporal state $\mathbf Z(t_q)\in\mathbb R^{512\times H_c\times W_c}$ is first projected to 128 channels using a $1\times1$ convolution. At scale $\ell$, let $\mathbf U\in\mathbb R^{128\times H_\ell\times W_\ell}$ denote the state feature map and $\mathbf D_\ell\in\mathbb R^{C_\ell\times H_\ell\times W_\ell}$ the spatially aligned detail feature map. A scale-specific $1\times1$ projection $\mathcal P_\ell$ maps the detail feature to 128 channels, yielding $\widehat{\mathbf D}_\ell=\mathcal P_\ell(\mathbf D_\ell)$. The fusion gate and output are defined as

\begin{equation}
\begin{aligned}
\mathbf G_\ell&=\sigma\!\left(\mathbf W_{g,\ell}*
[\mathbf U;\widehat{\mathbf D}_\ell]\right),\\
\mathcal F_\ell(\mathbf U,\mathbf D_\ell)
&=\operatorname{Refine}\left(
\mathbf U+\mathbf G_\ell\odot\widehat{\mathbf D}_\ell
\right),
\end{aligned}
\label{eq:sdp_fusion}
\end{equation}
where $\mathbf W_{g,\ell}$ is a learnable convolution kernel that produces a 128-channel gate, $\sigma$ denotes the sigmoid function, $*$ denotes convolution, $[\cdot;\cdot]$ denotes channel-wise concatenation, and $\odot$ denotes element-wise multiplication. Consequently, $\mathbf G_\ell\in\mathbb R^{128\times H_\ell\times W_\ell}$ adaptively controls the contribution of spatial details at each location and feature channel.

The refinement operator $\operatorname{Refine}$ applies a $3\times3$ depthwise convolution (DConv), a Gaussian error linear unit (GELU) activation, and a $1\times1$ pointwise convolution (PConv), followed by a residual connection:
\begin{equation}
\begin{aligned}
\operatorname{Refine}(\mathbf V)
=\mathbf V+
\operatorname{PConv}_{1\times1}\bigl(\operatorname{GELU}(
\operatorname{DConv}_{3\times3}(\mathbf V))).
\end{aligned}
\label{eq:detail_refine}
\end{equation}
This preserves the 128-channel representation while enhancing the fused spatial features.

\subsubsection{Detail-Guided Upsampling}

To progressively recover spatial resolution, we use a local aggregation mechanism inspired by the Local Attender in UPLiFT~\cite{uplift}. At each target scale $\ell$, the detail features guide the aggregation of neighboring vectors from the coarser state map $\mathbf U_{\ell+1}$. For a spatial location $u$ on the finer grid, let $\mathbf D_\ell(u)\in\mathbb R^{C_\ell}$ denote its detail feature vector. A scale-specific learnable projection $\mathbf W_{a,\ell}\in\mathbb R^{5\times C_\ell}$ generates five attention logits. These logits are combined with the first five channels of the detail feature to obtain the aggregation weights:

\begin{equation}
\begin{aligned}
\mathbf a_\ell(u)=\operatorname{softmax}\bigl(
\mathbf W_{a,\ell}\mathbf D_\ell(u)
+\mathbf D_{\ell,1:5}(u)
\bigr),
\end{aligned}
\label{eq:guided_attention}
\end{equation}
where $\mathbf D_{\ell,1:5}(u)\in\mathbb R^5$ denotes the first five channels of the detail feature, and the softmax is applied over the five neighboring positions. The five offsets are defined as $\boldsymbol\delta_k\in\{(0,0),(1,0),(-1,0),(0,1),(0,-1)\}$, corresponding to the center and its four adjacent locations on the coarser grid. 

The upsampled state vector is then computed as
\begin{equation}
\mathbf U^\uparrow_\ell(u)=
\sum_{k=1}^{5}a_{\ell,k}(u)\,
\mathbf U_{\ell+1}
\left(\lfloor u/2\rfloor+\boldsymbol\delta_k\right),
\label{eq:guided_upsample}
\end{equation}
where $a_{\ell,k}(u)$ is the attention weight for the $k$th neighboring position, and $\lfloor u/2\rfloor$ denotes the corresponding location on the coarser grid, with the floor operation applied independently to each spatial coordinate. Replicated padding is used at image boundaries. This operation doubles the spatial resolution while retaining the 128-channel feature dimension. The detail features at scale $\ell$ therefore guide the propagation of the coarser state, after which the upsampled state is fused with the same-scale detail features through GF.

Let $\mathcal U_\ell$ denote the detail-guided upsampling operator and $\mathbf U_\ell\in\mathbb R^{128\times H_\ell\times W_\ell}$ the fused state at scale $\ell$. Starting from the coarsest scale, SDP alternates detail-guided upsampling and gated fusion:

\begin{equation}
\begin{aligned}
\mathbf U_4&=\mathcal F_4(
\operatorname{Conv}_{1\times1}(\mathbf Z(t_q)),
\mathbf D_4),\\
\mathbf U_\ell&=\mathcal F_\ell(
\mathcal U_\ell(\mathbf U_{\ell+1},\mathbf D_\ell),
\mathbf D_\ell),\ell=3,2,1,\\
\mathbf E(t_q)&=\mathbf U_1\in\mathbb R^{128\times H\times W}.
\end{aligned}
\label{eq:dense_embedding}
\end{equation}

Here, $\operatorname{Conv}_{1\times1}$ projects the 512-channel temporal state to 128 channels, matching the channel dimension of the detail features after projection. The three successive upsampling stages restore the spatial grid from $H_c\times W_c$ to $H\times W$. The resulting dense embedding integrates historical temporal states with multiscale local spatial information at 10 m spatial resolution.

\subsection{Training Objectives}
\label{sec:loss_function}

We pretrain RingMo-Embedding on WRM2500 by jointly
optimizing future observation prediction and direct
auxiliary attribute supervision. Future observation
prediction encourages the representation to capture
surface evolution, while auxiliary supervision
provides explicit constraints on surface elevation,
canopy height, and vertical vegetation structure.
Both objectives operate on the same dense geospatial
embedding $\mathbf E(t_q)$, encouraging the
representation to retain complementary temporal,
spatial, and physical information.

\paragraph{Future Observation Prediction}

Historical observations from Sentinel-1 and
Sentinel-2 are used to construct the geospatial
embedding, while future observations from both
sensors serve as self-supervised prediction targets,
providing complementary radar and optical supervision.

For a target sensor $m\in\{\mathrm{S1},\mathrm{S2}\}$
and its $j$-th future acquisition at time
$t_{m,j}>t_q$, let $\boldsymbol\eta(t_{m,j})$
denote the sinusoidal encoding of the target
timestamp and $\delta_{m,j}$ the normalized
forecasting interval derived from $t_{m,j}-t_q$.
A sensor-specific prediction head
$\mathcal P_{\psi,m}$ generates the predicted
observation:

\begin{equation}
\widehat{\mathbf Y}_{m,j}
=
\mathcal P_{\psi,m}\bigl(
\mathbf E(t_q),
\boldsymbol\eta(t_{m,j}),
\delta_{m,j}
\bigr).
\label{eq:future_prediction}
\end{equation}

To account for differences in band counts,
temporal sampling, and valid spatial coverage,
we adopt a sensor-balanced masked mean squared
error over valid future measurements.
Let $\mathcal M^+$ denote the set of target
sensors with valid future measurements.
For sensor $m$, let $\Omega_m$ denote the set
of spatial locations with at least one valid
future observation, and let $\mathcal T^+_{m,u}$
denote the set of valid future acquisitions
at location $u$.
The valid band set for acquisition $j$ at
location $u$ is defined as

\begin{equation}
\mathcal C_{m,j,u}
=
\{c\mid M_{m,j,u,c}=1\},
\label{eq:valid_band_set}
\end{equation}
where $M_{m,j,u,c}\in\{0,1\}$ indicates the
validity of the target measurement.
Accordingly, $\mathcal T^+_{m,u}$ contains
acquisitions with at least one valid target
band, and $\Omega_m$ contains spatial locations
with at least one valid future acquisition.

Let $\widehat y_{m,j,u,c}$ and $y_{m,j,u,c}$
denote the predicted and observed values,
respectively. The prediction loss at each
spatial location is computed by averaging
over valid future acquisitions and bands:

\begin{equation}
\mathcal L_{m,u}
=
\frac{1}{|\mathcal T^+_{m,u}|}
\sum_{j\in\mathcal T^+_{m,u}}
\frac{1}{|\mathcal C_{m,j,u}|}
\sum_{c\in\mathcal C_{m,j,u}}
(\widehat y_{m,j,u,c}-y_{m,j,u,c})^2.
\label{eq:location_loss}
\end{equation}

The overall future prediction loss is obtained
by averaging across valid spatial locations
and available target sensors:

\begin{equation}
\mathcal L_{\mathrm{future}}
=
\frac{1}{|\mathcal M^+|}
\sum_{m\in\mathcal M^+}
\frac{1}{|\Omega_m|}
\sum_{u\in\Omega_m}
\mathcal L_{m,u}.
\label{eq:future_loss}
\end{equation}

This hierarchical reduction assigns equal
weight to each available target sensor while
accounting for differences in band counts,
temporal sampling, and valid spatial coverage.

\paragraph{Direct Auxiliary Attribute Supervision}

To complement future observation prediction, we
introduce direct supervision from three auxiliary
geospatial products: Copernicus DEM, canopy height
maps, and GEDI measurements. These products provide
complementary constraints on surface elevation
and vertical vegetation structure that are not
explicitly supervised by spectral prediction alone.

Let $\mathcal K=\{\mathrm{DEM},\mathrm{CHM},
\mathrm{GEDI}\}$ denote the three auxiliary
regression tasks. For each task $k\in\mathcal K$,
a task-specific regression head
$\mathcal H_{\gamma,k}$, parameterized by $\gamma$,
predicts the corresponding physical attributes
from the shared dense geospatial embedding:

\begin{equation}
\widehat{\mathbf A}_k
=
\mathcal H_{\gamma,k}\bigl(\mathbf E(t_q)\bigr).
\label{eq:auxiliary_prediction}
\end{equation}

Since the auxiliary attributes differ in their
physical ranges and numerical scales, we standardize
the reference measurements using task-specific
statistics. Let $a_{k,i}$ denote the $i$-th valid
reference measurement for task $k$, and let $\mu_k$
and $\sigma_k$ denote its mean and standard deviation
estimated from the training data. The standardized
regression target is defined as

\begin{equation}
\widetilde a_{k,i}
=
\frac{a_{k,i}-\mu_k}{\sigma_k}.
\label{eq:auxiliary_normalization}
\end{equation}

The regression heads predict attributes in the
standardized space. After spatially matching the
predictions with their corresponding reference
measurements, we compute the mean squared error
over valid supervision locations:

\begin{equation}
\mathcal L_k^{\mathrm{reg}}
=
\frac{1}{N_k}
\sum_{i=1}^{N_k}
\left(
\widehat a_{k,i}
-
\frac{a_{k,i}-\mu_k}{\sigma_k}
\right)^2,
\label{eq:auxiliary_regression}
\end{equation}
where $\widehat a_{k,i}$ denotes the predicted
standardized attribute and $N_k$ is the number
of valid reference measurements for task $k$.

The overall auxiliary supervision loss is obtained
by summing the individual regression losses:

\begin{equation}
\mathcal L_{\mathrm{sup}}
=
\sum_{k\in\mathcal K^+}
\mathcal L_k^{\mathrm{reg}},
\label{eq:auxiliary_map_loss}
\end{equation}
where $\mathcal K^+\subseteq\mathcal K$ denotes
the set of auxiliary tasks with valid reference
measurements.

Standardizing the regression targets reduces
differences in numerical scale among the auxiliary
attributes, while averaging over valid measurements
accounts for their different spatial coverage and
sampling densities. All auxiliary products are used
exclusively as supervision targets rather than
encoder inputs.

\paragraph{Joint Optimization}

The overall training objective jointly combines
future observation prediction and auxiliary
attribute regression:

\begin{equation}
\mathcal L_{\mathrm{total}}
=
\mathcal L_{\mathrm{future}}
+
\mathcal L_{\mathrm{sup}}.
\label{eq:total_loss}
\end{equation}

During pretraining, we jointly optimize the
parameters $\phi$, $\omega$, $\psi$, and $\gamma$
of the TL module, SDP module, sensor-specific
future prediction heads, and auxiliary regression
heads, respectively, while keeping the observation
encoder parameters $\theta$ frozen.
Future observations and auxiliary measurements
are used exclusively as supervision targets.

After pretraining, all prediction and regression
heads are discarded. The frozen observation
encoder, together with the learned TL and SDP
modules, produces a unified 128-dimensional
geospatial embedding for downstream tasks without
requiring future observations or auxiliary products
during embedding extraction.
\section{Experiments}
\subsection{Experimental Setup}
\label{sec:experimental_setup}

We pretrain RingMo-Embedding on the global multisource 
temporal dataset described in Section~\ref{sec:dataset}. 
For each query time, the model takes available observations 
from Sentinel-1 and Sentinel-2 within a 
maximum historical window of 365 days and learns to 
predict future Sentinel-1 and Sentinel-2 observations. 
The observation encoder is initialized with the pretrained 
OlmoEarth v1.3 Base weights~\cite{tseng2026olmoearth}, 
with 12 Transformer layers, a hidden dimension of 768, 
and 12 attention heads. We keep the encoder frozen 
throughout pretraining and optimize the temporal state 
and spatial detail modules as part of unified 
representation learning.

Each of the four temporal states has 128 channels, 
resulting in a 512-dimensional intermediate representation. 
Historical attention uses four attention heads and 
aggregates observations within 90  and 180 day windows. 
Local spatial attention operates on $4\times4$ windows. 
For the fast state, we set the temporal decay constant 
to 30 days. The periodic state uses a reference harmonic 
period of 90 days, with a ridge regularization coefficient 
of $10^{-3}$. Periodic estimation requires valid 
observations from at least six distinct acquisition dates 
spanning no less than 180 days, subject to additional 
observation quality and numerical stability checks.

The spatial detail module extracts features at four 
spatial scales, with 16, 32, 64, and 96 channels, 
respectively. Three successive stages of guided 
upsampling and multiscale feature fusion transform 
the intermediate temporal state into a dense 
128-dimensional embedding. 

We use the AdamW optimizer with an initial learning 
rate of $1\times10^{-4}$, a weight decay of $0.01$, and an effective 
batch size of $32$. The model is trained for  25,000 steps 
on single NVIDIA A100-SXM4 GPU with 80 GB of 
memory. We select the checkpoint with the lowest combined validation objective.

\subsection{Benchmark Datasets}

Our evaluation covers a diverse set of EO benchmarks 
spanning different geographic regions, observation 
modalities, temporal contexts, and spatial scales. 
We consider image classification, time-series 
classification, semantic segmentation, and future 
observation forecasting. In addition, we evaluate 
the embeddings as conditioning information for optical 
image reconstruction at different spatial resolutions. Table~\ref{tab:ringmo_main_comparison} summarizes the classification, segmentation, and forecasting benchmarks and their corresponding evaluation metrics. Image reconstruction results are reported in Tables ~\ref{tab:completion_10m} and ~\ref{tab:completion_submeter}.

\paragraph{Classification}
We use four classification tasks from 
GEO-Bench~\cite{lacoste2024geobench}: m-BigEarthNet 
for multilabel land-cover classification, m-So2Sat 
for local climate zone classification, m-Brick-Kiln 
for brick kiln recognition, and m-EuroSAT for land-use 
and land-cover classification. These tasks cover a 
range of natural and built environments and provide 
complementary assessments of semantic discrimination.

We further consider 
BreizhCrops~\cite{russwurm2019breizhcrops} and 
CropHarvest~\cite{tseng2021cropharvest} to evaluate 
classification from satellite time series. BreizhCrops provides Sentinel-2 observations and crop-type annotations across agricultural parcels in Brittany, France. For CropHarvest, we use the cropland identification task in Togo and the maize classification task in Kenya. Different from single-date classification, these tasks allow us to examine how information about surface evolution contributes to semantic recognition.

\paragraph{Semantic Segmentation}
We evaluate spatial representation quality on six 
segmentation benchmarks. Specifically, m-CashewPlant 
and m-SA-Crop-Type from GEO-Bench focus on cashew 
plantation delineation and crop-type mapping, 
respectively. PASTIS~\cite{garnot2021panoptic} 
provides multitemporal satellite observations and 
agricultural parcel annotations, while 
Sen1Floods11~\cite{bonafilia2020sen1floods11} 
addresses water and flood extent mapping. 
MADOS~\cite{kikaki2024mados} extends the evaluation 
to marine debris, pollutants, and other sea-surface 
features. We also include DynamicEarthNet-S2, 
a Sentinel-2-based adaptation of 
DynamicEarthNet~\cite{toker2022dynamicearthnet}, 
for temporally resolved land-cover mapping. Together, these benchmarks cover both relatively stable 
and dynamically changing surfaces, allowing us to 
evaluate spatially resolved semantics under different 
observation conditions.

\paragraph{Future Observation Forecasting}
We use EarthNet2021~\cite{requenamesa2021earthnet} 
to assess the predictive information retained in the 
learned embeddings. EarthNet2021 provides Sentinel-2 
time series and associated environmental variables 
for forecasting future surface observations. We 
evaluate performance on both in-distribution (IID) 
and out-of-distribution (OOD) test subsets. Unlike 
the original weather-conditioned setting, our 
evaluation excludes future meteorological variables 
and focuses on the predictive utility of representations 
derived from historical EO observations.

\paragraph{Image Reconstruction}
We evaluate embedding-guided RGB image reconstruction on
PASTIS-R and a custom sub-meter optical imagery dataset,
at spatial resolutions of 10~m and 0.75~m, respectively.
For each target image, we use a conditioning embedding
corresponding to the same calendar month.
The former examines the recoverability of spatial 
information at the embedding resolution, whereas the 
latter evaluates the utility of 10 m geospatial embeddings 
for reconstructing substantially finer-resolution imagery.

The sub-meter dataset is constructed from Jilin-1 optical 
imagery at a spatial resolution of 0.75~m, comprising 43,568 
images across 19 geographic regions worldwide. It covers 
diverse geographic environments, including urban areas, 
ports, airports, mountain lakes, bridges, and sports 
facilities. The training and test sets are geographically 
partitioned to evaluate image reconstruction in unseen regions. 
The training regions include Pudong (Shanghai), the Port 
of Singapore, Dammam Airport, Tianchi Lake in the Changbai 
Mountains, San Diego, the Golden Gate Bridge, the Sydney 
Opera House, Los Angeles International Airport, the 
Pentagon, Santiago International Airport, Sydney Airport, 
and the Allianz Arena in Munich. The test regions include 
Dubai, the Port of Tokyo, Paris Charles de Gaulle Airport, 
the Aswan Dam, the Leaning Tower of Pisa, the Hassan II 
Mosque, and Estadio da Luz in Lisbon. 

\subsection{Downstream Evaluation Protocol}

\paragraph{Baselines}
We compare RingMo-Embedding with a broad range of 
visual and geospatial foundation models. These include 
DINOv3 as a general-purpose visual representation model, 
along with AnySat, Clay, CopernicusFM, CROMA, Galileo, 
Panopticon, Prithvi-EO-2.0, Satlas, and TerraMind as 
representative EO foundation models. We also consider 
Presto, TESSERA, and OlmoEarth to examine the 
performance of different geospatial representation 
learning approaches. For image reconstruction, we focus 
on comparisons with the compact embeddings provided 
by AlphaEarth Foundations and OlmoEarth.

Given that RingMo-Embedding builds upon a pretrained 
observation encoder, we additionally consider an 
encoder-based baseline equipped with the same spatial 
detail module but without structured temporal state 
learning. This comparison helps separate the contribution 
of temporal modeling from that of access to fine-grained 
spatial information. We distinguish results obtained 
under our evaluation protocol from those reported 
in previous studies, taking differences in observation 
support and adaptation strategies into account.

\paragraph{Frozen-Embedding Evaluation}
To assess the information retained in the pretrained 
representations, we adopt a frozen-embedding evaluation 
protocol. The observation encoder, temporal state module, 
and spatial detail module remain fixed during downstream 
adaptation, and only the task-specific readouts are 
optimized.

Let $\mathbf{E}(t_q)\in\mathbb{R}^{H\times W\times128}$ 
denote the learned embedding at query time $t_q$. 
For a downstream task $k$, the prediction is given by

\begin{equation}
    \widehat{\mathbf{Y}}_k =
    \mathcal{G}_k
    \left(\mathbf{E}(t_q);\theta_k\right),
    \label{eq:downstream_readout}
\end{equation}

where $\mathcal{G}_k$ denotes the task-specific readout 
and $\theta_k$ represents its trainable parameters. 
This protocol separates representation learning from 
downstream adaptation, providing a common interface 
for evaluating the semantic, spatial, and predictive 
information encoded in the shared representation.

\paragraph{Classification and Segmentation}
For image-level classification, a linear projection 
maps the dense embedding to class scores, followed 
by spatial pooling. For parcel- and point-level 
classification, predictions are obtained from the 
corresponding annotated regions or locations. 
We optimize the readouts using cross-entropy for 
single-label classification and binary cross-entropy for multilabel classification.

For semantic segmentation, we use a $1\times1$ 
convolution to map the embedding at each spatial 
location to class logits. The readout is trained 
over valid labeled pixels. For datasets with temporally resolved annotations, we construct the embedding at the corresponding annotation time using only observations available up to that time.

We report overall accuracy (Acc.) for single-label 
classification, Macro-F1 and Micro-F1 for multilabel classification, and mean intersection over union (mIoU) for semantic segmentation. When a valid optical reference is unavailable, the corresponding spatial detail input is set to zero rather than constructed from additional observations.

\paragraph{Future Observation Forecasting}
On EarthNet2021, we use the first ten Sentinel-2 
frames as historical inputs and predict the subsequent 
twenty frames in the red, green, blue, and narrow 
near-infrared (B8A) bands. The forecasting readout 
predicts the future observations directly from the 
embedding and target time information, without 
feeding ground-truth future observations back into 
the model.

The historical context and reference imagery are 
restricted to observations available before or at 
the query time. The forecasting readout is optimized 
using masked mean absolute error (MAE). We report 
MAE and root mean square error (RMSE) to quantify 
spectral prediction accuracy, together with the 
MAE of the normalized difference vegetation index 
(NDVI-MAE) to assess the prediction of vegetation-related 
spectral variation. The same validation-selected 
checkpoint is used for both IID and OOD evaluations.

The ten-frame input sequence spans approximately 
45 days and therefore does not meet the minimum 
temporal support required by our periodic state. 
This benchmark primarily evaluates the predictive 
utility of the representation under limited 
historical context.

To prevent geographic data leakage, we verify that
the geographic regions used for RingMo-Embedding
pretraining do not overlap with the EarthNet2021
test regions in either the IID or OOD subset.

\paragraph{Image Reconstruction}
We incorporate the frozen geospatial embedding into 
an independent image reconstruction network through 
feature projection and multiscale fusion. Comparisons 
across embedding sources use the same completion 
architecture, masking strategy, and optimization 
budget, with reference-image availability documented 
for each setting.

We evaluate spatial information retention through image reconstruction at two resolutions: same-resolution reconstruction on PASTIS-R at 10 m and cross-resolution reconstruction of 0.75 m Jilin-1 imagery using 10 m embeddings. In both settings, the reconstruction network receives visible RGB pixels, a binary mask, and a geographically aligned embedding.

The PASTIS-R experiment uses 1,455 training images of $128\times128$ pixels. All embedding-based configurations share the reconstruction architecture, training protocol, and 64-channel conditioning interface. The training objective combines pixel-wise, directional gradient, and multiscale texture losses. Results are averaged over two random seeds with validation-based checkpoint selection. Within the SDP feature extraction pipeline used for the RingMo-Embedding-based configurations, a subset of reference features is derived from complete target-date Sentinel-2 observations before artificial RGB masking. This setting evaluates the recoverability of spatial information encoded in the available embedding.

For cross-resolution reconstruction, a FLUX-based conditional generation network fuses 10 m embeddings into the image latent space and is optimized using a flow-matching objective. The network is trained on 0.75 m Jilin-1 imagery from 12 geographic regions and evaluated on seven geographically disjoint test regions.

\paragraph{Experimental Controls}
For locally reproduced experiments, we use fixed 
data partitions and select checkpoints according 
to validation performance. Where observation support 
is comparable, we maintain consistent readout 
architectures and optimization budgets across models. 
Differences in spatial coverage, temporal context, 
and reference-image availability are documented 
when interpreting the results.

Ablation experiments are conducted using paired 
random seeds, with performance reported as the 
mean and sample standard deviation. Experiments 
involving different representation training or 
adaptation protocols are identified separately. 
The specific configurations and statistical 
procedures for ablation and representation analysis 
are described in the corresponding sections.

\subsection{Temporal Representation Evaluation}
\label{sec:temporal_evaluation}

Beyond task-level evaluation and component ablation,
we examine the temporal information retained in
RingMo-Embedding through two representation-level
evaluations: state-specific representation and
observation-dependent state utility. The former
assesses the functional specialization of individual
temporal states, while the latter examines their
activation and predictive utility under varying
observational support.

\subsubsection{State-Specific Representation}
\label{sec:state_specific_evaluation}

We use the normalized difference vegetation index (NDVI)
derived from Sentinel-2 as a common observable to
evaluate the information retained by the Static ($S$),
Trend ($T$), Periodic ($P$), and Fast ($F$) states.

Based on the observed temporal characteristics,
we construct four cohorts of real NDVI trajectories:
persistent levels, gradual trends, periodic variations,
and rapid changes, containing 32, 11, 6, and 8
trajectories, respectively. Each trajectory has its own
observation history, observation cutoff, and target dates.
The periodic cohort contains trajectories with reference
periods of 80--100 days, while the rapid-change cohort
includes five change cases and three stable controls.

For each trajectory, we define an observation
cutoff $q$ and construct the four 128-dimensional
temporal states from valid historical observations
within a maximum lookback window of 365 days.
All observations are processed using their original
acquisition timestamps and the fixed pretrained
representation parameters.

The Periodic state is estimated from valid historical
features using the same 90-day harmonic basis as in
pretraining. Its activation is determined over the
full valid input history available at the cutoff $q$,
requiring at least six distinct acquisition dates
spanning no less than 180 days, together with the
observation-quality and numerical-stability criteria.

For clarity, the qualitative examples display selected
temporal intervals rather than the entire input history
where appropriate. In particular, the full valid
observation history of the representative periodic
trajectory satisfies the activation criteria, and
the Periodic state is active at the cutoff $q$.
Once constructed at $q$, the four states are held
fixed for evaluation at subsequent target dates.

We fit a separate ridge regression readout for
each state. Each readout takes the form:
\begin{equation}
\begin{aligned}
\hat{y}_b(t) = {}&
a_b + \mathbf{u}_b^\top \mathbf{z}_b(q)
+ \mathbf{v}_b^\top \boldsymbol{\phi}(q,t) \\
&+ \mathbf{z}_b(q)^\top
\mathbf{W}_b \boldsymbol{\phi}(q,t),
\end{aligned}
\label{eq:temporal_state_readout}
\end{equation}
where $b \in \{S,T,P,F\}$,
$\mathbf{z}_b(q)$ denotes the corresponding temporal
state, and $\boldsymbol{\phi}(q,t)$ is a shared temporal
basis comprising the prediction lag and sine--cosine
terms for annual and 90-day cycles. The interaction
term enables the readout to characterize temporal
variations conditioned on the local surface
representation.

All four states are evaluated using identical input
observations, target dates, and regression formulations,
with target observations excluded from state construction.
In addition to RMSE and MAE, we employ regime-specific
metrics to characterize different temporal properties:
level and range errors for persistent levels, slope
error and direction agreement for gradual trends,
phase error for periodic variations, and change
magnitude error, detection rate, and direction
agreement for rapid changes.

The persistent-level and periodic cohorts use archived
evaluation data, whereas the gradual-trend and
rapid-change cohorts use development validation data.
For each cohort, results are averaged evaluation results, with identical
runs shared across the four states. Geographic groups,
trajectories within each group, and target dates within
each trajectory are equally weighted at their respective
levels. Change-specific metrics are computed on the
five rapid-change cases.

\subsubsection{Observation-Dependent State Utility}
\label{sec:observation_dependent_evaluation}

To examine how temporal representations adapt to
different observation conditions, we evaluate state
activation and source-observation prediction on 250
geographically held-out validation anchors, comprising
124 Sentinel-1 (S1) and 126 Sentinel-2 (S2)
prediction targets.

We compare single-observation inputs with historical
observation sequences and measure the activation rates
of $P$ and $F$, defined as the proportions of spatial
locations with nonzero states. These two states are
particularly relevant to observation-dependent
representation construction, as $P$ requires sufficient
temporal coverage for harmonic fitting, whereas $F$
requires preceding same-sensor observations to estimate
recent residuals. Prediction performance is evaluated
using MAE on normalized source-observation targets.

To further examine the predictive utility of individual
states, we calculate the paired prediction error
difference between each retrained state-removal variant
and the full configuration:

\begin{equation}
\Delta\mathrm{MAE}_b =
\mathrm{MAE}_{\mathrm{w/o}\,b}
-
\mathrm{MAE}_{\mathrm{Full}},
\quad b\in\{P,F\},
\label{eq:state_utility}
\end{equation}

where positive values indicate a predictive benefit
from retaining the corresponding state.

The evaluation is stratified by target sensor,
periodic observation support, recent input-feature
changes, and forecast horizon. The high-change
subgroup is defined using an input-feature
cosine-distance threshold derived from the training
set. The 95\% confidence intervals are estimated
using 2,000 paired bootstrap resamples of geographic
anchors, conditional on two training seeds and
without multiple-comparison correction.

\section{Results}

\subsection{Comparison with Existing Methods}
\label{sec:comparison}

\begin{table*}[!t]
\centering
\caption{Comparison with 13 visual and EO foundation models
across classification, semantic segmentation, and future
observation forecasting. Classification and segmentation
scores are reported in percentages, while forecasting MAE
is multiplied by $10^3$. The best and second-best results
in each column are indicated in bold and underlined,
respectively.}
\label{tab:ringmo_main_comparison}

\scriptsize
\setlength{\tabcolsep}{3.0pt}
\renewcommand{\arraystretch}{1.15}

\resizebox{\textwidth}{!}{%
\begin{tabular}{@{}l*{15}{c}@{}}

\toprule

\textbf{Model}
& \multicolumn{7}{c}{\textbf{Classification} ($\uparrow$)}
& \multicolumn{6}{c}{\textbf{Semantic segmentation} ($\uparrow$)}
& \multicolumn{2}{c}{\textbf{Forecasting} ($\downarrow$)} \\

\cmidrule(lr){2-8}
\cmidrule(lr){9-14}
\cmidrule(lr){15-16}

& \shortstack{m-Big\\EarthNet}
& \shortstack{m-So2Sat}
& \shortstack{m-Brick-\\Kiln}
& \shortstack{m-EuroSAT}
& \shortstack{Breizh\\Crops}
& \shortstack{Crop\\Harvest-\\Togo}
& \shortstack{Crop\\Harvest-\\Kenya}
& \shortstack{m-Cashew\\Plant}
& \shortstack{m-SA-\\Crop-Type}
& \shortstack{PASTIS}
& \shortstack{Sen1\\Floods11}
& \shortstack{MADOS}
& \shortstack{Dynamic\\EarthNet-\\S2}
& \shortstack{EarthNet\\2021 IID}
& \shortstack{EarthNet\\2021 OOD} \\

\midrule

\textit{Modality}
& S2 & S2 & S2 & S2 & S2 & S1+S2 & S2
& S2 & S2 & S1/S2 & S1 & S2 & S2
& S2 & S2 \\

\textit{Time series}
& $\times$ & $\times$ & $\times$ & $\times$
& $\checkmark$ & $\checkmark$ & $\checkmark$
& $\times$ & $\times$ & $\checkmark$
& $\times$ & $\times$ & $\checkmark$
& $\checkmark$ & $\checkmark$ \\

\textit{Metric}
& Micro-F1
& Acc. & Acc. & Acc. & Acc. & Acc. & Acc.
& mIoU & mIoU & mIoU & mIoU & mIoU & mIoU
& MAE & MAE \\

\midrule

AnySat
& 54.82 & 33.37 & 84.48 & 80.00
& 62.70 & 74.50 & \textbf{75.78}
& 22.75 & 26.67 & 40.90 & 77.51
& 41.08 & 38.42
& 58.02 & 62.77 \\

Clay
& 48.61 & 39.45 & 90.89 & 86.30
& 57.00 & 67.30 & 72.22
& 29.91 & 9.00 & 22.24 & 78.38
& 43.57 & 30.40
& 64.18 & 71.03 \\

CopernicusFM
& 64.60 & 50.30 & 85.90 & 84.70
& 65.50 & 70.60 & 69.27
& 32.25 & 26.88 & 24.51 & 77.71
& 40.60 & 39.53
& 65.70 & 74.31 \\

CROMA
& 61.94 & 47.97 & 89.49 & 84.60
& 69.00 & 76.50 & 40.09
& 23.50 & 30.21 & 44.55 & 78.81
& 60.64 & 40.74
& 64.33 & 72.85 \\

DINOv3
& 51.00 & 47.10 & 91.30 & 86.60
& 31.30 & 73.20 & 58.96
& 23.50 & 26.70 & 18.10 & --
& 53.50 & 33.10
& 57.12 & 62.72 \\

Galileo
& 58.01 & 55.78 & 90.39 & 92.80
& 69.70 & 77.50 & 64.42
& 23.60 & 9.49 & 39.09 & \underline{79.09}
& 65.86 & \underline{41.64}
& \underline{52.34} & \underline{54.77} \\

Panopticon
& 64.81 & \textbf{60.65}
& \underline{92.89} & \underline{95.20}
& 57.70 & 72.90 & 64.20
& 32.68 & 27.06 & 39.94 & 77.79
& \underline{66.57} & 37.76
& 58.46 & 63.33 \\

Presto
& -- & -- & -- & 91.15
& 60.90 & 72.50 & \textbf{75.78}
& 46.75 & \underline{31.31} & 28.75 & 77.81
& 46.74 & 35.04
& 54.43 & 56.69 \\

Prithvi v2
& 51.60 & 34.70 & 89.70 & 82.20
& 66.20 & 71.41 & 69.60
& \underline{46.80} & 24.70 & 37.20 & --
& 50.90 & 38.26
& 58.18 & 62.55 \\

Satlas
& 45.87 & 48.38 & 86.09 & 78.70
& 64.60 & 74.35 & 68.60
& 33.71 & 7.17 & 13.82 & 36.88
& 39.17 & 35.39
& 70.70 & 76.05 \\

TerraMind
& 64.01 & 47.16 & 92.19 & 85.70
& 66.40 & 77.50 & \underline{74.89}
& 45.84 & 23.73 & 40.85 & 78.06
& \textbf{74.28} & \textbf{43.88}
& 58.99 & 65.56 \\

TESSERA
& -- & -- & -- & --
& -- & \underline{81.01} & --
& -- & -- & \underline{51.56} & --
& -- & --
& -- & -- \\

OlmoEarth v1.3
& \underline{65.57} & \underline{58.11}
& 92.09 & 93.50
& \underline{77.18} & \textbf{81.21} & 64.20
& 20.66 & 27.29 & \textbf{53.09} & \textbf{79.90}
& 51.29 & 38.01
& 65.37 & 70.09 \\

\midrule

\textbf{Ours}
& \textbf{68.64} & 57.96
& \textbf{98.00} & \textbf{96.60}
& \textbf{79.16} & 80.07 & 64.25
& \textbf{53.78} & \textbf{33.91}
& 51.24 & 78.94 & 57.43 & 41.56
& \textbf{23.38} & \textbf{26.62} \\

\bottomrule

\end{tabular}%
}

\vspace{3pt}

\begin{minipage}{\textwidth}
\scriptsize
\textit{Note:} S1 and S2 denote Sentinel-1 and Sentinel-2,
respectively.
$\checkmark$ indicates time-series input;
-- denotes an unavailable result.
$\uparrow$/$\downarrow$ indicate that higher/lower values
are better.
\end{minipage}

\end{table*}

Table~\ref{tab:ringmo_main_comparison} compares RingMo-Embedding with 13 visual and EO foundation models across three task types: seven classification settings, six semantic segmentation benchmarks, and two test subsets of EarthNet2021. RingMo-Embedding achieves the best reported results on 8 of the 15 metrics, including four classification scores, two segmentation scores, and all forecasting metrics. It also improves upon OlmoEarth v1.3 on 11 metrics. 

\subsubsection{Classification}

\begin{figure}[!t]
    \centering
    \includegraphics[width=\columnwidth]
    {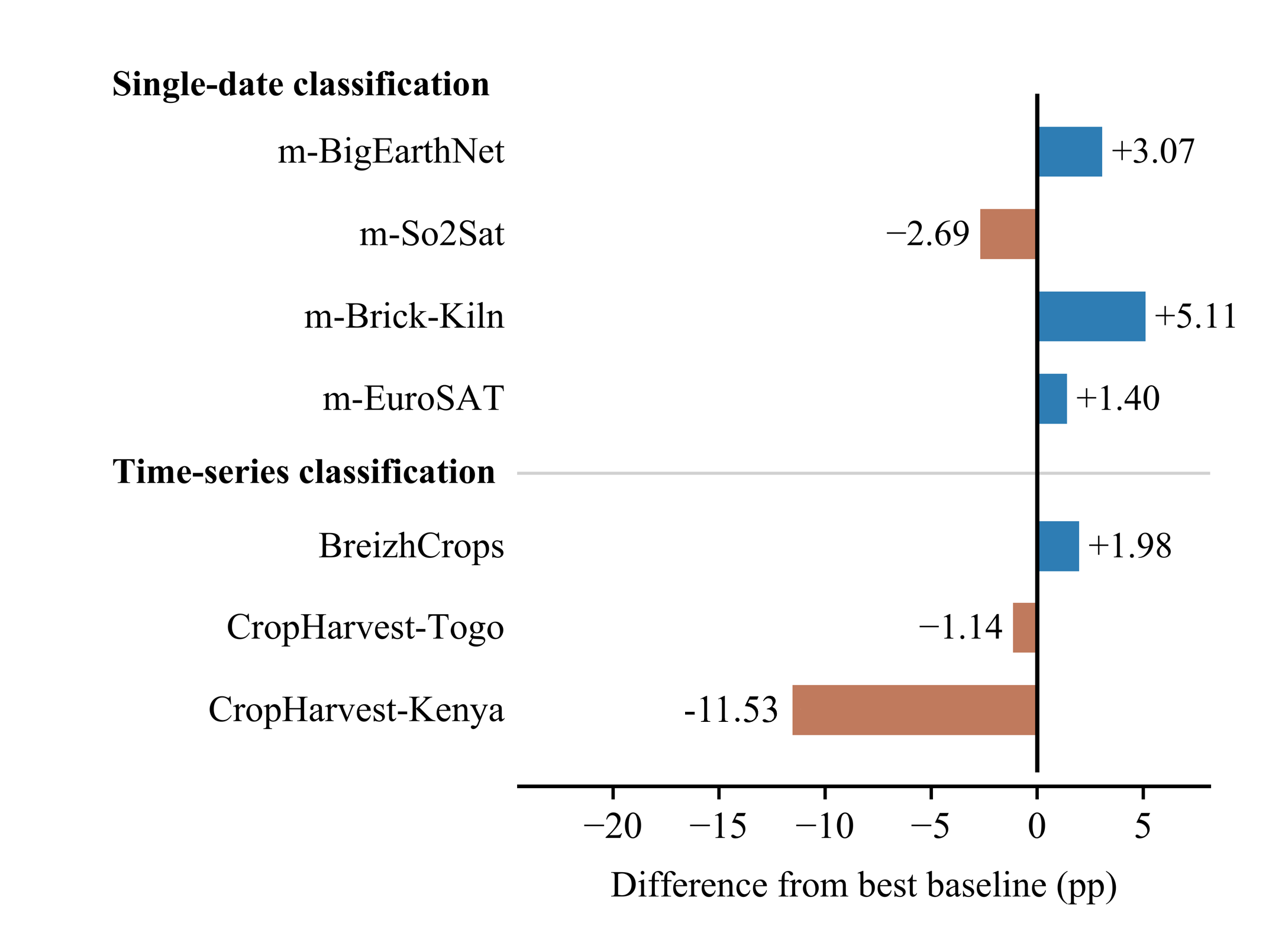}
    \caption{Classification performance differences between RingMo-Embedding and the best-performing baseline for each benchmark in Table~\ref{tab:ringmo_main_comparison}. Bars report differences in percentage points.}
    \label{fig:ringmo_classification}
\end{figure}

RingMo-Embedding ranks first on three of the four single-date classification benchmarks (Fig.~\ref{fig:ringmo_classification}). Relative to the best corresponding baselines, Micro-F1 on m-BigEarthNet increases from 65.57\% to 68.64\%, and accuracy on m-Brick-Kiln and m-EuroSAT increases from 92.89\% to 98.00\% and from 95.20\% to 96.60\%, respectively. The gains are consistent with the retention of pretrained semantic features and the recovery of local spatial cues through SDP, which are available even without a temporal sequence. On m-So2Sat, accuracy reaches 57.96\%, compared with 60.65\% for Panopticon. 

With time-series inputs, accuracy on BreizhCrops increases from 77.18\% with OlmoEarth v1.3 to 79.16\% with RingMo-Embedding. The improvement is consistent with TL retaining historical growth trajectories that help distinguish crop types with similar instantaneous spectra. On CropHarvest-Togo and CropHarvest-Kenya, RingMo-Embedding achieves accuracies of 80.07\% and 64.25\%, respectively, compared with best baseline scores of 81.21\% and 75.78\%. The Kenya result is nevertheless close to that of OlmoEarth v1.3, which is 64.20\%. 

The performance difference between the two CropHarvest tasks reflects their distinct classification requirements. RingMo-Embedding achieves 80.07\% accuracy on Togo, where the task focuses on distinguishing cropland from non-cropland. On Kenya, which requires identifying maize against other crops and non-crop land covers, the accuracy decreases to 64.25\%. This difference may be related to the finer-grained spectral and phenological cues required for crop-specific discrimination, which are not explicitly targeted by the general surface-evolution pretraining objective. The distinct test supports of the two benchmarks should also be considered when interpreting their results.

\subsubsection{Semantic Segmentation}

\begin{figure*}[!t]
\centering
\includegraphics[
width=0.9\textwidth,
height=0.9\textheight,
keepaspectratio
]{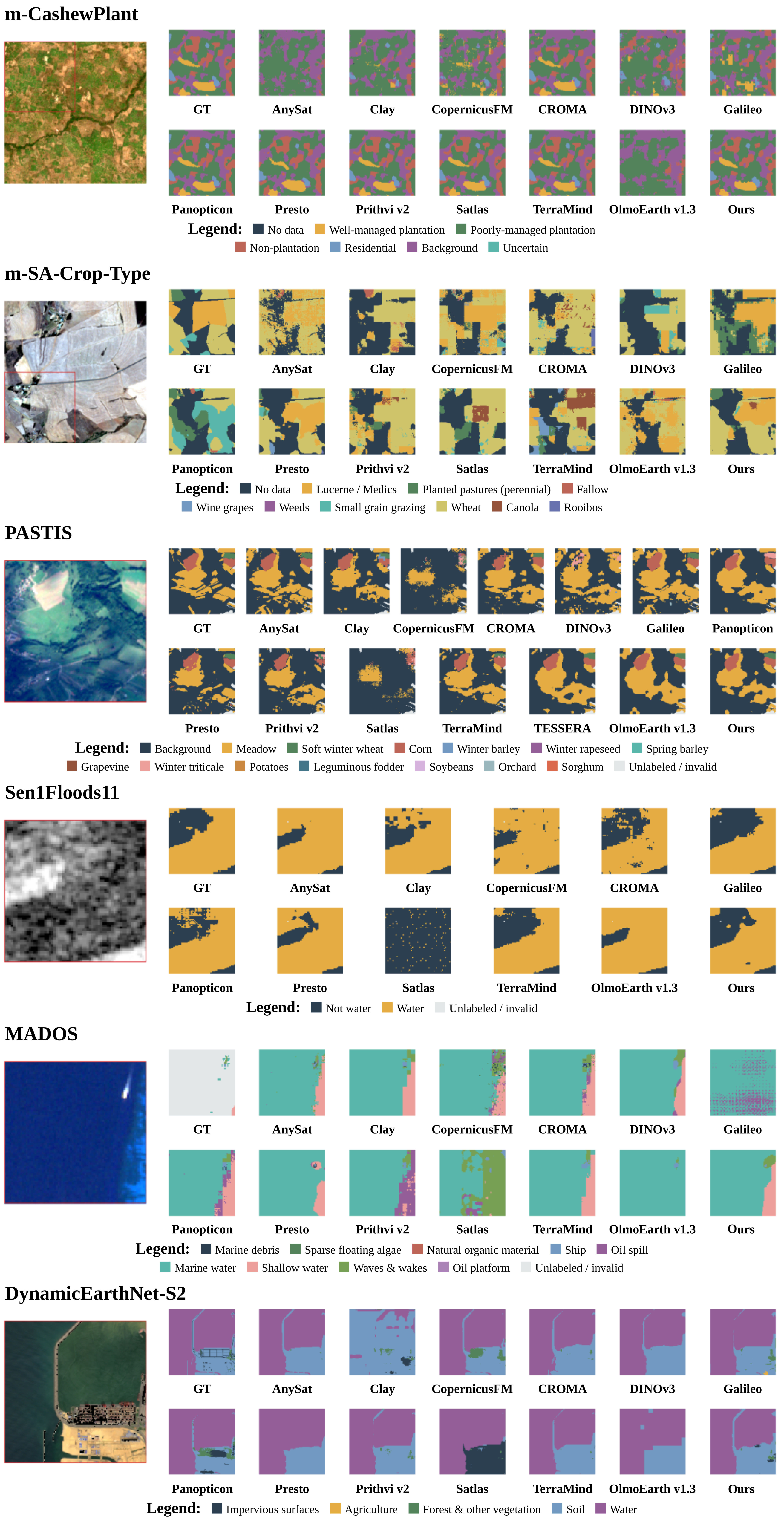}
\caption{Qualitative semantic segmentation results on six benchmarks, from top to bottom: m-CashewPlant, m-SA-Crop-Type, PASTIS, Sen1Floods11, MADOS, and DynamicEarthNet-S2. The left column shows input imagery and the evaluation regions outlined in red. GT denotes the ground-truth label map; colors denote semantic classes as specified in the legends.}
\label{fig:ringmo_segmentation}
\end{figure*}

On m-CashewPlant and m-SA-Crop-Type, RingMo-Embedding increases the best baseline mIoU from 46.80\% to 53.78\% and from 31.31\% to 33.91\%, respectively. Relative to OlmoEarth v1.3, mIoU on m-CashewPlant rises from 20.66\% to 53.78\%, with additional gains on MADOS and DynamicEarthNet-S2. On PASTIS and Sen1Floods11, RingMo-Embedding reaches 51.24\% and 78.94\% mIoU, within 1.85 and 0.96~pp of the best reported results. The larger gains on agricultural benchmarks are consistent with SDP retaining parcel geometry and boundaries that are attenuated on the coarse state grid. On MADOS, RingMo-Embedding trails TerraMind by 16.85~pp. A possible reason is that discriminating spectrally similar marine surface classes and sparse targets requires class-specific spectral information in addition to spatial continuity. On Sen1Floods11, water delineation from a single SAR acquisition may already benefit strongly from backscatter contrast, leaving less scope for gains from historical state modeling.

Figure~\ref{fig:ringmo_segmentation} illustrates how these quantitative gains translate into spatial predictions. On m-CashewPlant, RingMo-Embedding recovers the distribution of plantation and non-plantation regions more closely than OlmoEarth v1.3, particularly in the elongated yellow regions. On m-SA-Crop-Type and PASTIS, it preserves connected agricultural parcels and boundaries between neighboring classes, whereas several baselines introduce fragmented regions or merge adjacent parcels. On Sen1Floods11, the main water--land transition is retained, and on DynamicEarthNet-S2, the prediction follows the major shoreline and adjacent surface regions. The MADOS example illustrates the distinction between the dominant marine-water class and smaller coastal structures. Together, these examples illustrate the preservation of local geometry and spatial organization beyond category-level recognition.


\subsubsection{Future Observation Forecasting}

RingMo-Embedding achieves the lowest MAE, RMSE, and NDVI-MAE on both the IID and OOD test subsets of EarthNet2021. Compared with Galileo, the strongest forecasting baseline in Table~\ref{tab:ringmo_main_comparison}, MAE decreases from 0.05234 to 0.02338 on IID and from 0.05477 to 0.02662 on OOD, corresponding to reductions of 55.33\% and 51.40\%, respectively. The corresponding RMSE reductions are 52.76\% and 47.11\%. NDVI-MAE decreases from 0.31876 to 0.10687 on IID and from 0.27552 to 0.10042 on OOD, reducing vegetation-index prediction errors by 66.47\% and 63.55\%. These gains are consistent with the alignment between future-observation pretraining and the forecasting task: TL retains historical evolution cues, while SDP supplies local spatial information for dense spectral prediction. In particular, the substantial reduction in NDVI-MAE suggests that the predictive representation is useful for vegetation-related variation rather than only broad scene appearance. The improvement on OOD further indicates that this combination remains effective under the evaluated distribution shift.

\begin{figure*}[!t]
\centering
\includegraphics[
    width=0.9\textwidth,
    height=0.9\textheight,
    keepaspectratio
]{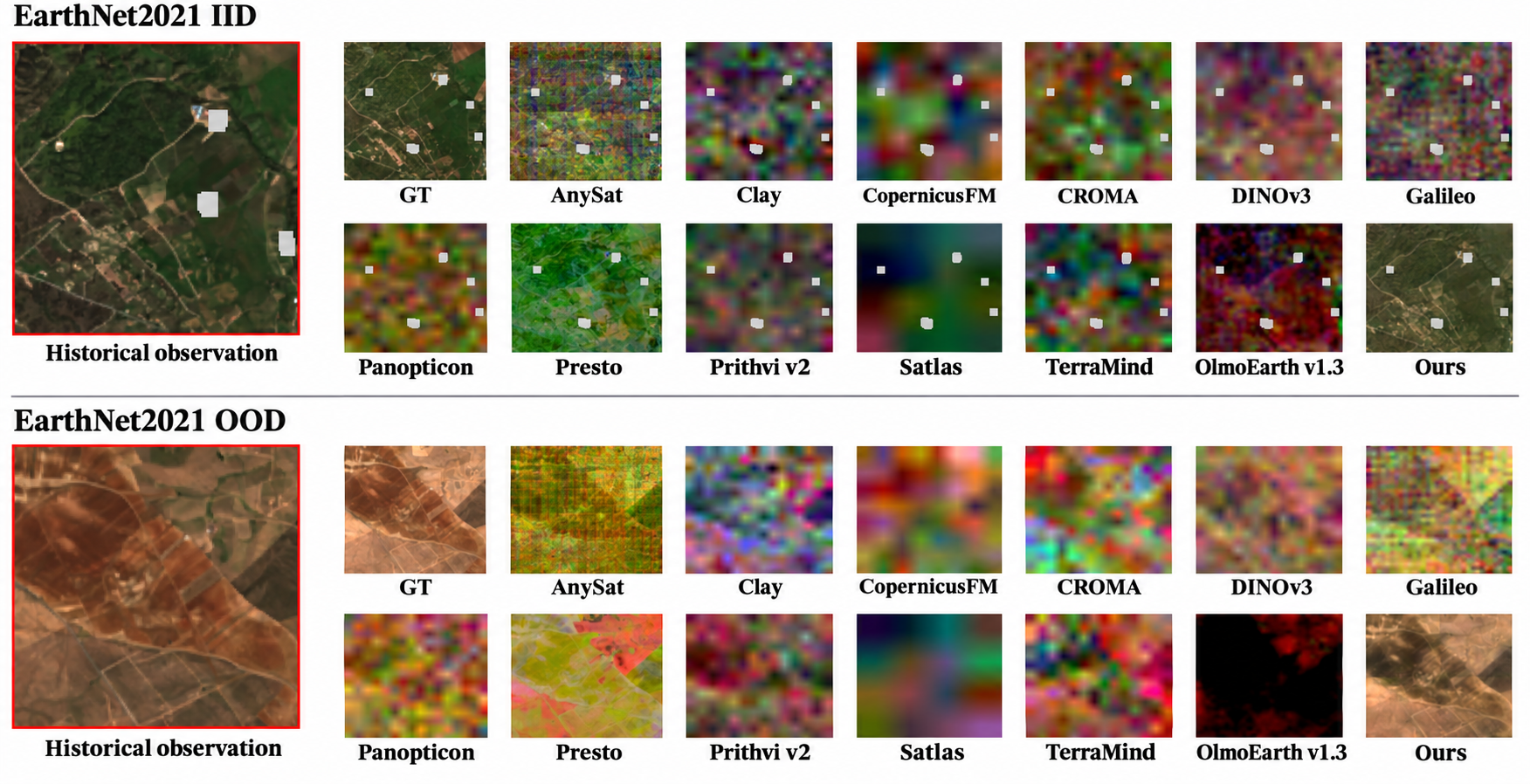}
\caption{Qualitative future observation forecasting on EarthNet2021. IID and OOD examples for the 20th future frame. Each panel shows a historical observation, the ground-truth image (GT), and model predictions. IID and OOD denote in-distribution and out-of-distribution, respectively.}
\label{fig:ringmo_forecasting}
\end{figure*}

The predictions in Fig.~\ref{fig:ringmo_forecasting} illustrate differences in both appearance and spatial organization. In the IID example, several baselines yield blurred or noisy patterns that obscure field boundaries and linear structures, while RingMo-Embedding preserves the dominant vegetation cover, road network, and spatial contrast of the ground-truth image. Its frame MAE is 0.02555, compared with 0.03885 for Prithvi v2 and 0.04163 for Galileo. In the OOD example, RingMo-Embedding reconstructs the broad brown and green surface patterns and connected parcel boundaries, attaining a frame MAE of 0.02072 compared with 0.03843 for Galileo. The preservation of spectral appearance and scene layout is consistent with the joint retention of temporal context and local spatial features. This interpretation is further supported by the temporal and spatial ablations in Section~\ref{sec:ablation}.

\subsection{Embedding-Guided Image Reconstruction}
\label{sec:image_completion}

\begin{figure*}[!t]
\centering
\subfloat[]{\includegraphics[width=\textwidth,height=0.36\textheight,keepaspectratio]{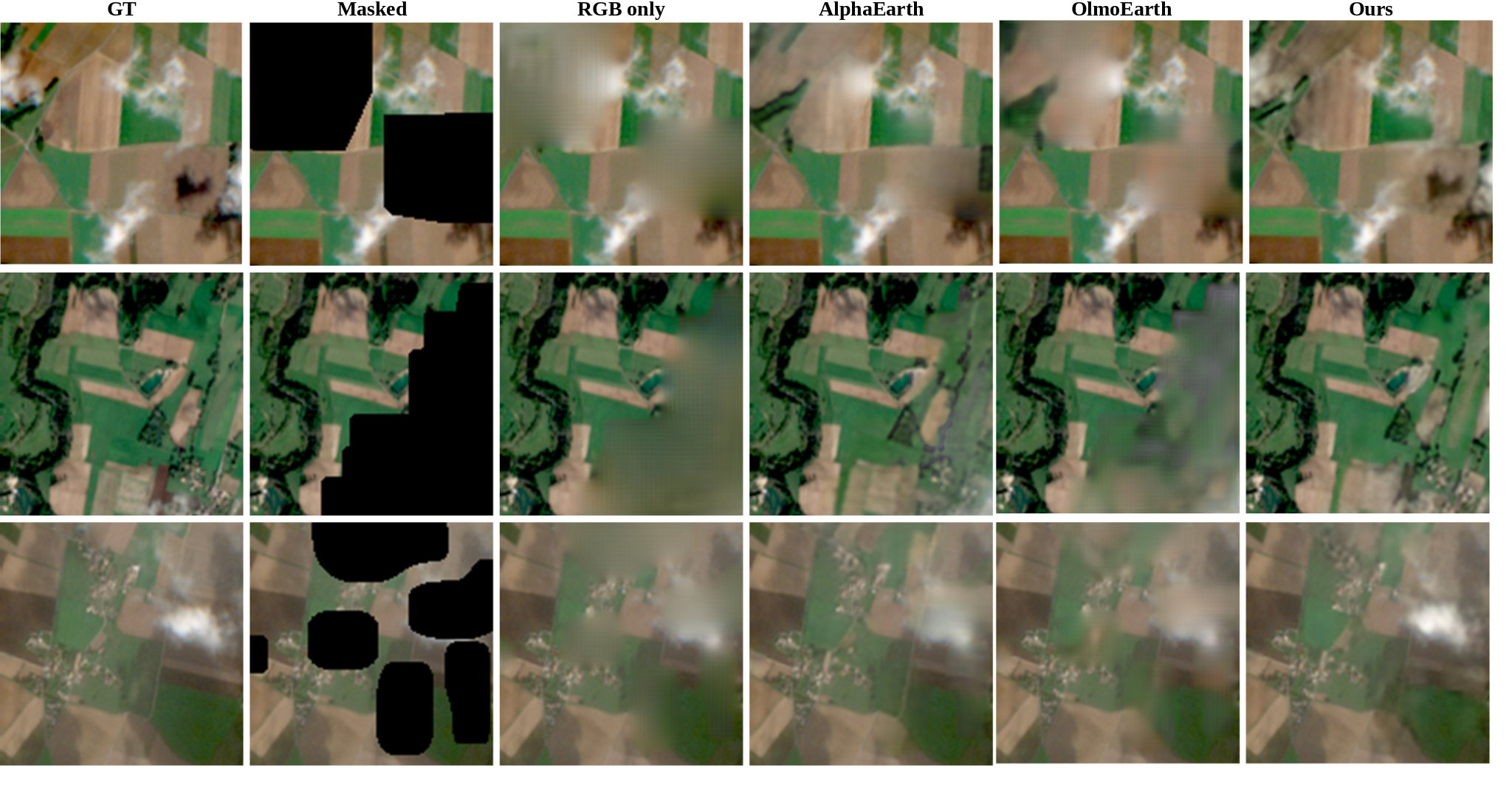}\label{fig:completion_10m}}\par\smallskip
\subfloat[]{\includegraphics[width=\textwidth,height=0.36\textheight,keepaspectratio]{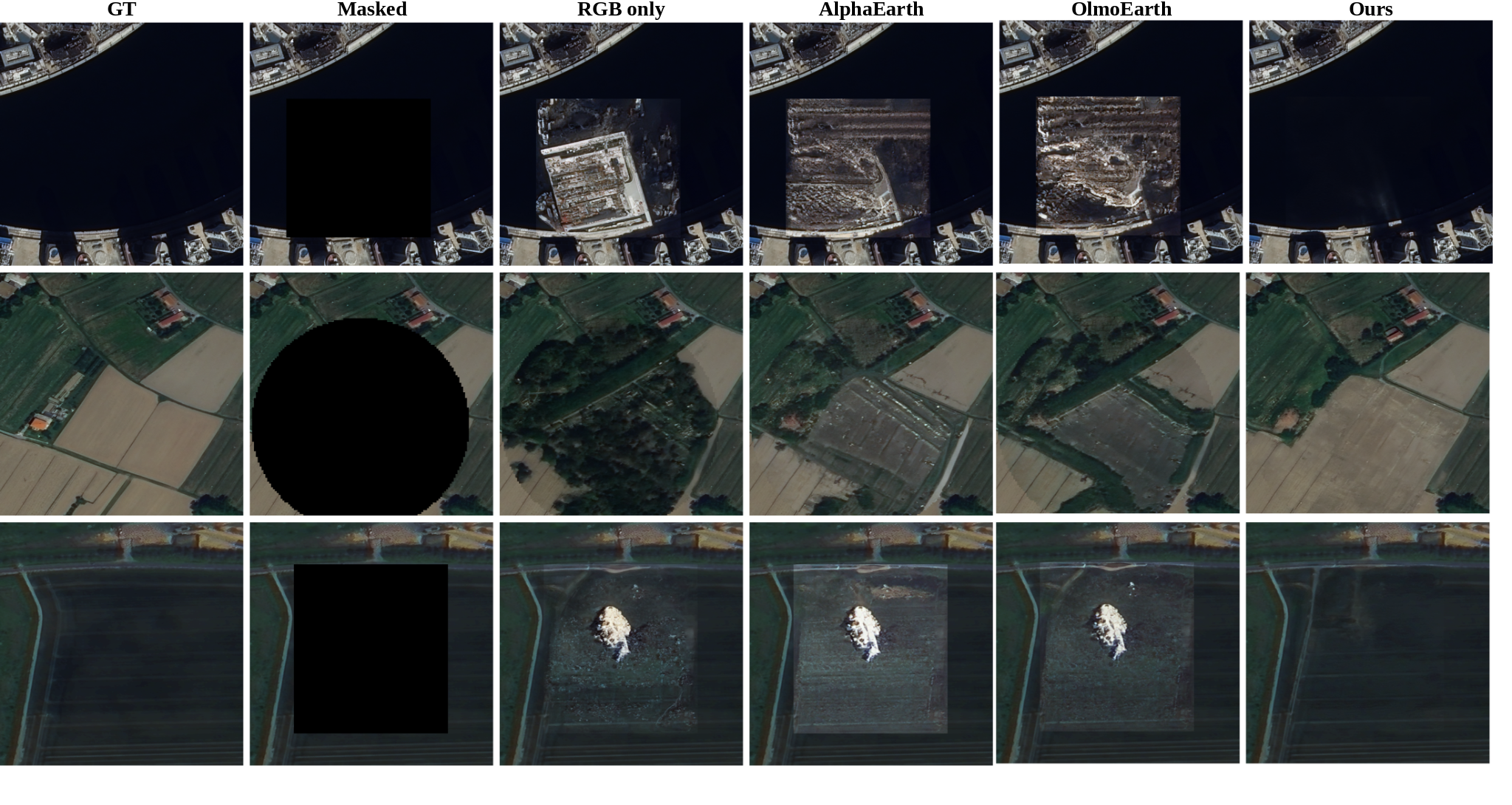}\label{fig:completion_submeter}}
\caption{Qualitative embedding-guided RGB image reconstruction. (a) Same-resolution reconstruction on PASTIS-R (10~m); (b) cross-resolution reconstruction on Jilin-1 imagery (0.75~m). Columns show the ground-truth image (GT), masked input, RGB-only reconstruction, and reconstructions conditioned on AlphaEarth, OlmoEarth, and RingMo-Embedding.}
\label{fig:image_completion}
\end{figure*}

\subsubsection{Same-Resolution Image Reconstruction}
\label{sec:same_resolution_completion}

\begin{table}[!t]
\centering
\caption{Same-resolution RGB image reconstruction on PASTIS-R (10 m). All embedding-based configurations use
64-channel inputs. Bold indicates the best result
for each metric.}
\label{tab:completion_10m}
\scriptsize
\setlength{\tabcolsep}{2.0pt}
\renewcommand{\arraystretch}{1.15}
\resizebox{\columnwidth}{!}{
\begin{tabular}{lcccccc}
\toprule
& \multicolumn{4}{c}{Masked Region}
& \multicolumn{2}{c}{Full Image} \\
\cmidrule(lr){2-5}
\cmidrule(lr){6-7}
Method
& PSNR $\uparrow$
& SSIM $\uparrow$
& MAE $\downarrow$
& MSE $\downarrow$
& PSNR $\uparrow$
& SSIM $\uparrow$ \\
\midrule
RGB only
& 20.426 & 0.5130 & 0.0852 & 0.01612
& 23.979 & 0.7739 \\
AlphaEarth
& 23.065 & 0.6718 & 0.0659 & 0.01312
& 26.618 & 0.8479 \\
OlmoEarth
& 21.831 & 0.5673 & 0.0724 & 0.01434
& 25.384 & 0.7980 \\
Ours
& \textbf{27.897}
& \textbf{0.8384}
& \textbf{0.0299}
& \textbf{0.00236}
& \textbf{31.443}
& \textbf{0.9265} \\
\bottomrule
\end{tabular}
}
\end{table}

In 10 m RGB image reconstruction, RingMo-Embedding achieves the best results on all six metrics in Table~\ref{tab:completion_10m}. Relative to AlphaEarth, masked-region PSNR increases from 23.065 to 27.897~dB (+4.832~dB), and SSIM increases from 0.6718 to 0.8384. MAE decreases from 0.0659 to 0.0299 and MSE from 0.01312 to 0.00236, corresponding to reductions of 54.6\% and 82.0\%. Full image SSIM reaches 0.9265, compared with 0.8479 for AlphaEarth and 0.7980 for OlmoEarth. With the conditioning dimension held fixed, these gains are consistent with SDP preserving spatially aligned local features, enabling the reconstruction network to recover information beyond the visible RGB context. The availability of complete target-date reference features in the affected configurations also provides direct evidence about masked content, making this experiment a measure of encoded information recoverability.

In Fig.~\ref{fig:image_completion}(a), RingMo-Embedding restores the continuation of field boundaries across irregular masks in the first example. In the second, it recovers elongated field structures and their arrangement near wooded regions, while the RGB-only and OlmoEarth reconstructions exhibit substantial smoothing. In the third, it better preserves the arrangement of agricultural parcels and local patterns around settlements, including the appearance of bright cloud regions in the ground-truth image. The improved continuity of boundaries and recovery of local appearance are consistent with the multiscale detail pathway providing spatially aligned conditioning rather than relying solely on contextual extrapolation.

\subsubsection{Cross-Resolution Image Reconstruction}
\label{sec:cross_resolution_completion}

\begin{table}[!t]
\centering
\caption{Cross-resolution RGB image reconstruction on 0.75 m Jilin-1 imagery using 10 m geospatial embeddings. Bold indicates the best result for each metric.}
\label{tab:completion_submeter}
\scriptsize
\setlength{\tabcolsep}{2.0pt}
\renewcommand{\arraystretch}{1.15}
\resizebox{\columnwidth}{!}{
\begin{tabular}{lcccccc}
\toprule
& \multicolumn{4}{c}{Masked Region}
& \multicolumn{2}{c}{Full Image} \\
\cmidrule(lr){2-5}
\cmidrule(lr){6-7}
Method
& PSNR $\uparrow$
& SSIM $\uparrow$
& MAE $\downarrow$
& MSE $\downarrow$
& PSNR $\uparrow$
& SSIM $\uparrow$ \\
\midrule
RGB only
& 15.864 & 0.4136 & 0.1426 & 0.04543
& 19.306 & 0.7214 \\
AlphaEarth
& 14.987 & 0.3782 & 0.1554 & 0.04442
& 18.430 & 0.7023 \\
OlmoEarth
& 16.062 & 0.4155 & 0.1368 & 0.03916
& 19.505 & 0.7215 \\
Ours
& \textbf{22.366}
& \textbf{0.5624}
& \textbf{0.0870}
& \textbf{0.02290}
& \textbf{25.809}
& \textbf{0.7936} \\
\bottomrule
\end{tabular}
}
\end{table}

As shown in Table~\ref{tab:completion_submeter},
RingMo-Embedding achieves the best results across all six
metrics. Compared with OlmoEarth, masked-region PSNR
increases from 16.062 to 22.366~dB (+6.304~dB), and SSIM
increases from 0.4155 to 0.5624. MAE and MSE decrease
from 0.1368 to 0.0870 and from 0.03916 to 0.02290,
respectively. Full image SSIM reaches 0.7936, compared
with 0.7023 for AlphaEarth and 0.7215 for OlmoEarth.
Notably, AlphaEarth yields lower masked-region SSIM than
RGB-only conditioning (0.3782 versus 0.4136), whereas
OlmoEarth provides only a marginal improvement (0.4155).
These results indicate that the effectiveness of coarse
geospatial embeddings in sub-meter image reconstruction
depends on the information they preserve, rather than
their availability alone.

The improvements of RingMo-Embedding can be interpreted
from two complementary perspectives. First, its temporal
learning mechanism explicitly models persistent surface
properties, gradual trends, periodic variations, and
short-term changes through progressive updates of
historical observations. Rather than relying solely on
representations aggregated over a predefined observation
window, RingMo-Embedding provides a time-conditioned
representation of the surface state corresponding to the
target acquisition period. This temporal consistency is
particularly important for reconstructing dynamic
landscapes, where changes in vegetation, water extent,
and land use may otherwise introduce discrepancies
between the conditioning embedding and the target image.

Second, the spatial detail preservation mechanism retains
local geometric structures and spatial relationships
through multiscale feature extraction and detail-guided
feature recovery. Given the substantial resolution gap
between the 10 m embeddings and 0.75 m target imagery,
such spatial information provides additional constraints
on the plausible configurations of surface objects,
reducing geographically inconsistent generation.

The qualitative examples in Fig.~\ref{fig:image_completion}(b)
further illustrate these advantages. In the harbor scene,
the three baselines generate land-like or built structures
within the masked water region, whereas RingMo-Embedding
maintains the continuous water surface and surrounding
waterfront. In the agricultural scene, RingMo-Embedding
recovers the large light-colored parcel and its boundary
with neighboring vegetation; alternative reconstructions
introduce woodland or substantially alter the parcel
appearance. In the third example, the baselines introduce
a bright object absent from the ground-truth image,
whereas RingMo-Embedding guides the reconstruction toward
the continuous dark field.

Together, these results suggest that the benefit of RingMo-Embedding for cross-resolution reconstruction lies in providing temporally consistent and spatially
informative conditioning. Rather than directly encoding
sub-meter textures, the representation constrains the
surface state and spatial configuration of the missing
region, while the visible high-resolution context and
the generative prior supply finer-scale appearance
information.

\subsection{Ablation Studies}
\label{sec:ablation}

We investigate the contributions of TL, comprising four state branches ($S$, $T$, $P$, and $F$), and SDP across five classification and segmentation benchmarks and two EarthNet2021 subsets. The full configuration, integrating TL and SDP, corresponds to RingMo-Embedding. Table~\ref{tab:component_ablation} summarizes the results using the primary evaluation metric of each benchmark.

\begin{table*}[!t]
\centering
\caption{Component ablations of RingMo-Embedding across
classification, semantic segmentation, and future observation
forecasting benchmarks. Results are reported as mean $\pm$
sample standard deviation. Classification and segmentation
scores are expressed in percentages, while forecasting errors
are scaled by $10^3$. Bold denotes the full configuration,
and blue indicates an ablated mean that improves upon the
full configuration.}
\label{tab:component_ablation}
\footnotesize
\setlength{\tabcolsep}{3pt}
\renewcommand{\arraystretch}{1.15}
\resizebox{\textwidth}{!}{%
\begin{tabular}{@{}lccccccc@{}}
\toprule

& \multicolumn{2}{c}{Classification}
& \multicolumn{3}{c}{Semantic Segmentation}
& \multicolumn{2}{c}{Forecasting} \\

\cmidrule(lr){2-3}
\cmidrule(lr){4-6}
\cmidrule(lr){7-8}

& m-BigEarthNet
& BreizhCrops
& m-CashewPlant
& PASTIS
& DynamicEarthNet-S2
& EarthNet2021
& EarthNet2021 \\

Variant
& Micro-F1 $\uparrow$
& Accuracy $\uparrow$
& mIoU $\uparrow$
& mIoU $\uparrow$
& mIoU $\uparrow$
& IID MAE $\downarrow$
& OOD MAE $\downarrow$ \\

\midrule

\textbf{Full (TL+SDP)}
& $\bm{68.55\pm0.08}$
& $\bm{79.157\pm0.002}$
& $\bm{53.79\pm0.75}$
& $\bm{51.35\pm0.78}$
& $\bm{41.53\pm1.68}$
& $\bm{23.358\pm0.024}$
& $\bm{26.622\pm0.047}$ \\

\midrule

w/o $S$
& $68.01\pm0.37$
& $78.58\pm0.01$
& $52.23\pm0.04$
& $49.56\pm0.74$
& $39.96\pm1.46$
& $23.438\pm0.187$
& $26.676\pm0.034$ \\

w/o $T$
& $68.04\pm0.12$
& $78.83\pm0.04$
& $51.76\pm1.42$
& $49.71\pm0.15$
& $38.79\pm0.46$
& $23.443\pm0.050$
& $26.779\pm0.096$ \\

w/o $P$
& $68.23\pm0.33$
& \textcolor{blue}{$79.34\pm0.12$}
& \textcolor{blue}{$53.91\pm1.11$}
& $49.64\pm1.28$
& $40.34\pm2.25$
& \textcolor{blue}{$23.346\pm0.004$}
& \textcolor{blue}{$26.595\pm0.036$} \\

w/o $F$
& \textcolor{blue}{$68.94\pm0.14$}
& $79.12\pm0.28$
& $53.41\pm0.68$
& $50.66\pm1.27$
& $40.85\pm2.42$
& $23.568\pm0.098$
& $26.663\pm0.200$ \\

\midrule

w/o SDP
& $60.27\pm0.20$
& $77.30\pm0.11$
& $22.39\pm0.31$
& $43.70\pm0.82$
& $37.76\pm0.47$
& $28.664\pm0.191$
& $32.569\pm0.029$ \\

\bottomrule
\end{tabular}%
}

\par\smallskip
\begin{minipage}{\textwidth}
\scriptsize
Forecasting results are obtained over two random seeds.
The periodic state ($P$) is inactive on EarthNet2021;
differences for w/o $P$ therefore reflect retraining rather
than the removal of active periodic information.
\end{minipage}

\end{table*}

\subsubsection{Temporal State Learning}
\label{sec:ablation_temporal}

For temporal component ablation, we remove one state
branch ($S$, $T$, $P$, or $F$) at a time and retrain the
remaining branches and source-observation prediction heads.
The corresponding 128-channel slot is zero-filled at state
concatenation to preserve the 512-channel fusion interface.
Shared parameter initialization, data ordering, and training
schedules are matched within each random seed.

\begin{figure}[!t]
\centering
\includegraphics[width=\columnwidth]
{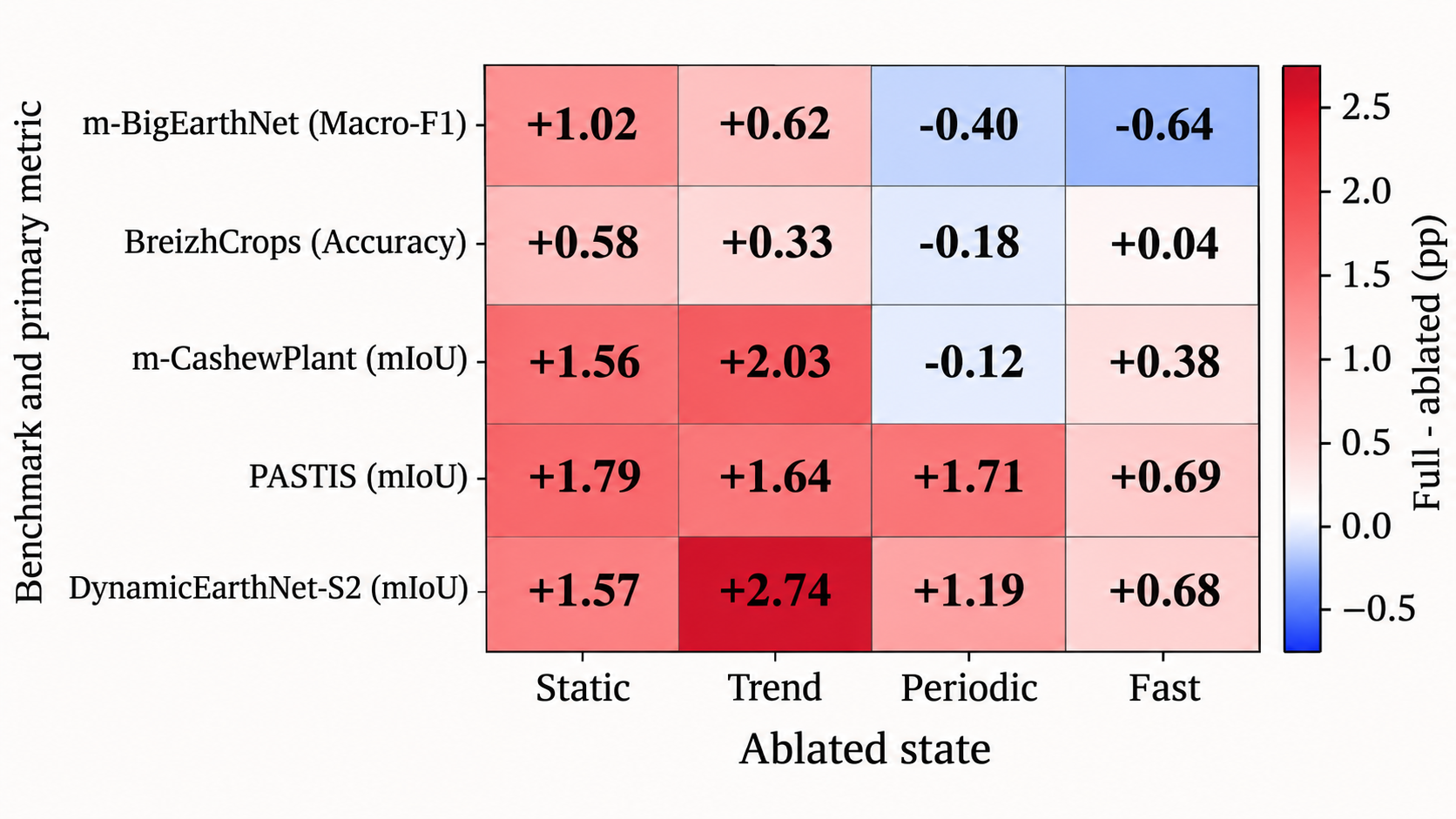}
\caption{Contributions of individual temporal states to
classification and semantic segmentation. Each cell reports
the score of the full configuration minus that of the
corresponding ablated variant in percentage points.
Red and blue indicate positive and negative differences,
respectively.}
\label{fig:temporal_ablation}
\end{figure}

The results in Table~\ref{tab:component_ablation} and
Fig.~\ref{fig:temporal_ablation} reveal distinct yet
complementary roles of the temporal states. Removing either
$S$ or $T$ degrades the primary metric across all seven
evaluation settings, suggesting that persistent surface
properties and gradual evolution provide broadly useful
information for downstream tasks. For single-date inputs,
however, these gains also reflect the learned feature
transformations rather than the exploitation of temporal
history alone.

The complementarity of the four states is most evident on
PASTIS and DynamicEarthNet-S2, where removing any state
reduces mIoU on both benchmarks. In contrast to
category-level recognition, temporal segmentation requires
both spatial discrimination and the characterization of
surface evolution. The consistent degradation across these
two benchmarks supports the joint use of persistent,
gradual, periodic, and short-term information in a unified
representation.

The contributions of $P$ and $F$ are more task-dependent.
Removing $P$ slightly improves classification on BreizhCrops
and segmentation on m-CashewPlant, while removing $F$
improves classification on m-BigEarthNet. These results
suggest that explicitly modeling different temporal
components does not necessarily benefit every individual
task. Moreover, when $P$ or $F$ is inactive, the observed
differences arise from changes in representation learning
during retraining rather than the direct contribution of
the corresponding state at inference.

On EarthNet2021, removing $S$, $T$, or $F$ increases mean
MAE on both subsets. The largest state-specific degradation
is associated with $F$ on IID and $T$ on OOD, consistent
with the complementary roles of recent deviations and
gradual evolution in forecasting. Nevertheless, the modest
magnitude of these changes suggests that the temporal
states and the spatial detail pathway may retain partially
overlapping information. Since $P$ is inactive under the
available EarthNet2021 observation history, its ablation
does not directly evaluate the contribution of periodic
information.

Overall, the results support the joint use of structured
temporal states for a transferable representation across
heterogeneous tasks, rather than optimizing the temporal
structure for any single benchmark.

\subsubsection{Spatial Detail Preservation}
\label{sec:ablation_spatial}

To assess the contribution of spatial detail preservation,
we remove the entire spatial detail pathway while retaining
the same pretrained temporal states. 

As shown in Table~\ref{tab:component_ablation}, removing
SDP degrades performance across all seven evaluation
settings. The largest degradation occurs on m-CashewPlant,
with a decrease of 31.40 percentage points in mIoU,
highlighting the importance of local spatial structures
for dense prediction. The substantial degradation on
m-BigEarthNet further suggests that spatial detail is
not exclusively beneficial to boundary-sensitive tasks
but also provides discriminative information for semantic
recognition.

The contribution of SDP extends beyond spatial
understanding to temporal prediction. Its inclusion
reduces MAE by 18.51\% and 18.26\% on the IID and OOD
subsets of EarthNet2021, respectively. These improvements
suggest that accurate modeling of surface evolution
requires not only temporal dependencies but also the
preservation of spatial heterogeneity. The multiscale
detail pathway complements the temporal states with
spatially aligned local information that may otherwise
be attenuated during temporal aggregation.

These results support the complementary roles of TL and
SDP in unified Earth-state representation learning.
While TL characterizes the temporal evolution of the
Earth's surface, SDP preserves its local spatial
organization, enabling the resulting representation
to support semantic understanding, dense prediction,
and future observation forecasting.

\subsection{Temporal Representation Analysis}
\label{sec:temporal_analysis}

Following the evaluation protocols in
Section~\ref{sec:temporal_evaluation}, we analyze
the functional specialization of individual temporal
states and their predictive utility under different
observation conditions. These analyses complement
task-level ablations by examining the temporal
information retained in RingMo-Embedding.

\subsubsection{State-Specific Representation}
\label{sec:state_specific_information}

\begin{table}[!t]
\centering
\caption{State-specific representation evaluation on
real NDVI trajectories. Each column uses the corresponding
temporal state together with the shared temporal basis.
Bold denotes the best mean within each row.}
\label{tab:SDP_states}
\footnotesize
\setlength{\tabcolsep}{3pt}
\renewcommand{\arraystretch}{1.12}

\begin{tabular*}{\columnwidth}{
@{\extracolsep{\fill}}lcccc@{}
}
\toprule
Metric & $S$ only & $T$ only & $P$ only & $F$ only \\
\midrule

\multicolumn{5}{l}{\textit{Persistent Level}} \\

RMSE $\downarrow$
& \textbf{0.0440} & 0.0483 & 0.0508 & 0.0532 \\

MAE $\downarrow$
& \textbf{0.0314} & 0.0344 & 0.0379 & 0.0412 \\

Level error $\downarrow$
& \textbf{0.0303} & 0.0332 & 0.0373 & 0.0397 \\

Range error $\downarrow$
& \textbf{0.0087} & 0.0108 & 0.0143 & 0.0185 \\

\midrule

\multicolumn{5}{l}{\textit{Gradual Trend}} \\

RMSE $\downarrow$
& 0.1613 & \textbf{0.1113} & 0.2170 & 0.1937 \\

MAE $\downarrow$
& 0.1358 & \textbf{0.0909} & 0.1915 & 0.1750 \\

Slope error $\downarrow$
& 0.2220 & \textbf{0.1452} & 0.2041 & 0.1734 \\

Direction (\%) $\uparrow$
& 50.6 & \textbf{75.0} & 32.1 & 53.0 \\

\midrule

\multicolumn{5}{l}{\textit{Periodic Variation}} \\

RMSE $\downarrow$
& 0.2195 & 0.2239 & \textbf{0.1864} & 0.2705 \\

MAE $\downarrow$
& 0.1878 & 0.1905 & \textbf{0.1548} & 0.2190 \\

Phase error ($^\circ$) $\downarrow$
& 79.15 & 77.88 & \textbf{64.66} & 70.74 \\

\midrule

\multicolumn{5}{l}{\textit{Rapid Change}} \\

RMSE $\downarrow$
& 0.1534 & 0.1473 & 0.1550 & \textbf{0.1041} \\

MAE $\downarrow$
& 0.1109 & 0.1111 & 0.1434 & \textbf{0.0858} \\

Change error $\downarrow$
& 0.1177 & 0.1145 & 0.1703 & \textbf{0.0668} \\

Detection (\%) $\uparrow$
& 54.2 & 62.5 & 50.0 & \textbf{70.8} \\

Direction (\%) $\uparrow$
& 66.7 & 66.7 & 54.2 & \textbf{95.8} \\

\bottomrule
\end{tabular*}

\par\smallskip
\begin{minipage}{\columnwidth}
\scriptsize
Results are averaged over three cohort-specific 
runs, shared across all four states within each cohort.
Change error, detection rate, and direction agreement
in the rapid-change cohort are evaluated on the five
change cases, excluding the three stable controls.
\end{minipage}
\end{table}

\begin{figure*}[!t]
\centering
\includegraphics[width=0.49\textwidth]
{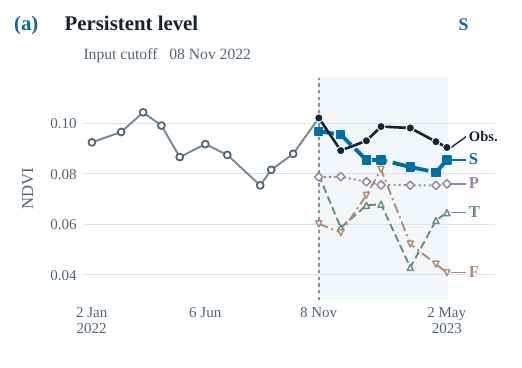}\hfill
\includegraphics[width=0.49\textwidth]
{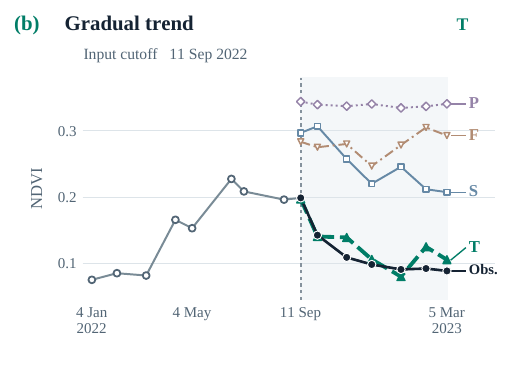}\par\smallskip
\includegraphics[width=0.49\textwidth]
{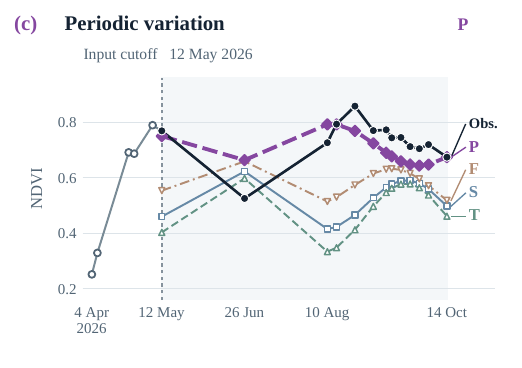}\hfill
\includegraphics[width=0.49\textwidth]
{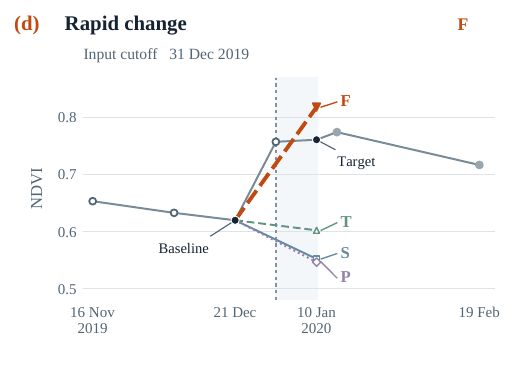}

\caption{Temporal information retained by the
Static ($S$), Trend ($T$), Periodic ($P$), and
Fast ($F$) states across four representative NDVI
trajectories: (a) persistent level, (b) gradual trend,
(c) periodic variation, and (d) rapid change.
Open circles denote historical observations,
filled dark circles denote target observations,
and vertical dashed lines indicate observation
cutoffs. Colored curves represent estimates from
individual temporal states. In (c), only a subset of the historical NDVI
observations is displayed for clarity. The temporal
states are constructed from valid multisensor
observations within the 365-day lookback window. In (d), each prediction
segment connects the pre-change baseline to a single
target-date estimate. Vertical scales differ across
panels.}
\label{fig:SDP_states}
\end{figure*}

Table~\ref{tab:SDP_states} reveals a consistent
correspondence between the temporal behavior of the
observed surface and the relative performance of
individual states. Each state
achieves the best results in the temporal regime
associated with its modeling mechanism, indicating
functional specialization beyond generic temporal
feature aggregation.

\paragraph{Static State}

For persistent levels, $S$ achieves the lowest errors
across all evaluation metrics, reducing the level
and range errors by 8.73\% and 19.44\% relative to
their respective next best results.
As illustrated in Fig.~\ref{fig:SDP_states}(a),
the estimates from $S$ remain close to the observed
NDVI level throughout the prediction interval.

This behavior is consistent with the hold transition
and quality-aware updates of $S$, which favor the
preservation of persistent surface properties while
attenuating short-term observation fluctuations.
The Static state therefore provides a stable
representational basis across acquisition times.

\paragraph{Trend State}

For gradual trends, $T$ provides the most accurate
estimates of both change rates and directions,
reducing the slope error by 16.26\% and increasing
direction agreement from 53.0\% to 75.0\% relative
to the corresponding next best results.

Fig.~\ref{fig:SDP_states}(b) illustrates that $T$
more closely follows the continuation of a declining
trend and its subsequent stabilization. The observed
advantage is consistent with its elapsed-time-dependent
transition, which retains information about gradual
surface evolution between irregular observations.
The Trend state thus complements persistent surface
properties with information about their evolution.

\paragraph{Periodic State}

For periodic variations near the reference temporal
scale, $P$ achieves the lowest RMSE and phase error,
reducing them by 15.08\% and 8.59\%, respectively,
relative to their next best results.

As shown in Fig.~\ref{fig:SDP_states}(c), $P$
more closely follows repeated declines and recoveries
in the observed NDVI trajectory. This behavior is
consistent with weighted harmonic regression after
removing constant and linear components, enabling
the representation to retain recurrent surface
variations beyond persistent levels and gradual
trends.

\paragraph{Fast State}

For rapid changes, $F$ achieves the lowest change
magnitude error and the highest direction agreement,
reducing the former by 41.66\% relative to the next
best state and reaching 95.8\% in the latter.

In Fig.~\ref{fig:SDP_states}(d), $F$ preserves
the direction of a substantial NDVI increase already
evident in the latest input observation, whereas
the other states fail to retain this direction at
the target date. This behavior aligns with the
same-sensor residual input and 30-day decay mechanism,
which emphasize recent departures from previously
observed surface conditions.

Across the four temporal regimes, the state yielding
the most accurate NDVI estimates changes systematically
with the temporal characteristics of the observed
surface. This correspondence is reflected not only
in pointwise prediction errors but also in
regime-specific measures of persistent levels,
trend slopes, periodic phases, and rapid changes.

These results provide representation-level evidence
of functional specialization aligned with the four
temporal modeling mechanisms. By organizing persistent
properties, gradual evolution, recurrent variations,
and recent changes into distinct state components,
RingMo-Embedding retains complementary temporal
information within a unified representation.
This specialization provides a representation-level
explanation for the joint contributions of the four
states observed in the temporal segmentation
benchmarks in Section~\ref{sec:ablation_temporal}.

\subsubsection{Observation-Dependent State Utility}
\label{sec:observation_dependent_utility}

\begin{table}[!t]
\centering
\caption{Observation-dependent activation of the
Periodic and Fast states and the corresponding
source-observation prediction performance.}
\label{tab:observation_support}
\footnotesize
\setlength{\tabcolsep}{3pt}
\renewcommand{\arraystretch}{1.15}

\begin{tabular*}{\columnwidth}{
@{\extracolsep{\fill}}llccc@{}
}
\toprule
Target & Input
& \multicolumn{2}{c}{Activation (\%)}
& MAE $\downarrow$ \\
\cmidrule(lr){3-4}
& & $P$ & $F$ & \\
\midrule

\multirow{2}{*}{S1}
& Single
& 0.00 & 0.00 & 0.04403 \\
& Sequence
& 88.71 & 95.97 & \textbf{0.04332} \\

\midrule

\multirow{2}{*}{S2}
& Single
& 0.00 & 0.00 & 0.03028 \\
& Sequence
& 96.36 & 98.40 & \textbf{0.02996} \\

\bottomrule
\end{tabular*}

\par\smallskip
\begin{minipage}{\columnwidth}
\scriptsize
Activation rates denote the proportions of spatial
locations with nonzero states within each target-sensor
group. MAE is evaluated on normalized source-observation
prediction targets. Single and Sequence denote
single-observation and historical-sequence inputs,
respectively.
\end{minipage}
\end{table}

\paragraph{Observation-Dependent Activation}

As shown in Table~\ref{tab:observation_support},
both $P$ and $F$ remain inactive under single-observation
inputs. With historical observation sequences,
their activation rates increase to 88.71--96.36\%
and 95.97--98.40\%, respectively, accompanied by
lower prediction errors for both target sensors.

This activation pattern reflects the dependence of
temporal state construction on observational support.
Periodic and recent-change information is incorporated
when the available observations support its estimation,
while a consistent representation interface is
maintained under insufficient temporal coverage.

Consequently, RingMo-Embedding accommodates both
isolated observations and historical sequences
within the same representation framework, allowing
additional temporal information to be incorporated
as observational support increases. This property
is particularly relevant to Earth observation,
where temporal coverage varies across regions,
sensors, and acquisition conditions.

\begin{figure}[!t]
\centering
\includegraphics[width=\columnwidth]
{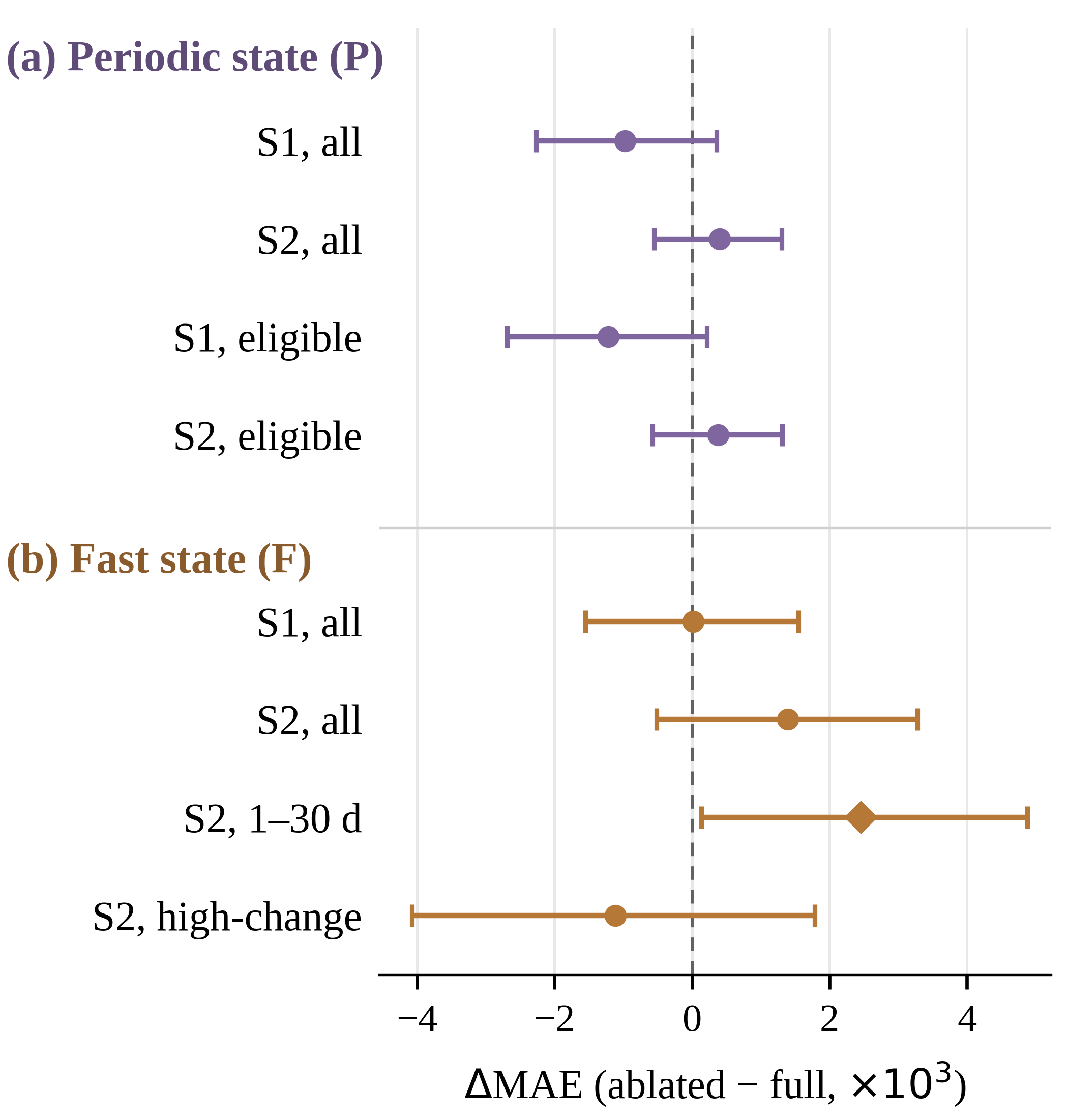}

\caption{Observation- and scale-dependent predictive
utility of (a) the Periodic state ($P$) and (b) the
Fast state ($F$). Markers indicate mean paired
$\Delta$MAE, scaled by $10^3$, and error bars denote
95\% paired-anchor bootstrap confidence intervals.
S1/S2 denote Sentinel-1/2 prediction targets;
all denotes all anchors for the target sensor;
eligible denotes anchors satisfying the periodic
support criterion; high-change denotes anchors
with large recent input-feature changes; and
1--30 d denotes forecast horizons of 1--30 days.
The diamond indicates the interval excluding zero.}
\label{fig:source_diagnostic}
\end{figure}

\paragraph{Temporal Scale-Dependent Predictive Utility}

Fig.~\ref{fig:source_diagnostic} further reveals
that the predictive utility of temporal states varies
with the target sensor and forecast horizon.

The clearest benefit is observed for $F$ in
short-horizon S2 forecasting. Across 77 anchors
with forecast horizons of 1--30 days, retaining
$F$ reduces MAE by 0.002459, with a 95\% paired
bootstrap confidence interval of
$[0.000138,0.004876]$. This improvement is observed
under both training seeds.

The horizon-specific benefit aligns with the
30-day decay mechanism and the improved retention
of recent NDVI changes demonstrated in
Section~\ref{sec:state_specific_information}.
Together, these results connect the information
retained by the Fast state with its predictive
utility at a corresponding temporal scale.

The predictive contributions of $P$ vary across
target sensors and observation conditions, with
the corresponding confidence intervals including
zero. Its relative advantage in representing
recurrent NDVI variations nevertheless highlights
the distinction between temporal information
retention and its utility for a particular prediction
target. The value of individual states therefore
depends on the correspondence between observational
support, retained temporal information, and
prediction requirements.

Overall, these analyses characterize RingMo-Embedding
through two complementary properties: functional
specialization across temporal states and
observation-dependent state construction.
By organizing historical observations according
to distinct temporal mechanisms and incorporating
state information according to observational
support, RingMo-Embedding provides a structured
representation of surface properties and their
evolution across irregular and incomplete
observation conditions.

\subsection{Complementarity with Existing Embeddings}
\label{sec:embedding_complementarity}

\begin{table}[!t]
\centering
\caption{Joint encoding of RingMo-Embedding with existing geospatial embeddings. Bold denotes the best result in each column.}
\label{tab:embedding_complementarity}
\footnotesize
\setlength{\tabcolsep}{3pt}
\renewcommand{\arraystretch}{1.12}

\resizebox{\columnwidth}{!}{%
\begin{tabular}{@{}lcccc@{}}
\toprule
& \multicolumn{2}{c}{Classification}
& Segmentation
& Forecasting \\
\cmidrule(lr){2-3}
\cmidrule(lr){4-4}
\cmidrule(lr){5-5}

Representation
& Macro-F1 $\uparrow$
& Micro-F1 $\uparrow$
& mIoU $\uparrow$
& MAE $\downarrow$ \\
\midrule

Ours
& 64.62
& 68.46
& 51.23
& \textbf{0.033363} \\

Ours + AE$_{64}$
& \textbf{67.32}
& \textbf{70.50}
& 52.57
& 0.035044 \\

Ours + OE$_{64}$
& 65.11
& 68.94
& 53.47
& 0.033561 \\

Ours + OE$_{128}$
& 65.82
& 69.27
& \textbf{54.70}
& 0.034772 \\

\bottomrule
\end{tabular}%
}

\par\smallskip
\begin{minipage}{\columnwidth}
\scriptsize
AE$_{64}$ denotes the 64-dimensional AlphaEarth embedding;
OE$_{64}$ and OE$_{128}$ denote the 64- and 128-dimensional
OlmoEarth embeddings, respectively. Classification and
segmentation scores are percentages; MAE is unscaled.
\end{minipage}
\end{table}

We further evaluate the extensibility of RingMo-Embedding by jointly encoding it with 64-dimensional AlphaEarth embeddings and 64- or 128-dimensional OlmoEarth embeddings. The additional features are incorporated before channel projection in Spatial Detail Preservation. Table~\ref{tab:embedding_complementarity} reports the results of this separate evaluation configuration.

All three joint configurations improve the reported classification and segmentation scores over standalone RingMo-Embedding. Adding AE$_{64}$ increases Macro-F1 from 64.62\% to 67.32\% and Micro-F1 from 68.46\% to 70.50\%. Adding OE$_{128}$ increases mIoU from 51.23\% to 54.70\%. In forecasting, the standalone representation achieves the lowest MAE (0.033363), indicating that external embeddings provide no additional forecasting gain in this setting. Joint encoding may improve recognition because independently trained embeddings retain different discriminative cues. For forecasting, the future-observation objective already emphasizes predictive information, and introducing external features through a fixed-width projection may dilute those cues when their temporal support or learning objectives differ. These results motivate task-dependent use of external embeddings.

Joint encoding also improves image reconstruction at the fixed 64-channel PASTIS-R conditioning interface. Adding RingMo-Embedding to AlphaEarth increases masked-region PSNR from 23.065 to 28.151~dB and SSIM from 0.6718 to 0.8513. Adding it to OlmoEarth increases PSNR from 21.831 to 27.865~dB and SSIM from 0.5673 to 0.8384. The AlphaEarth combination achieves the highest masked-region PSNR and SSIM, exceeding standalone RingMo-Embedding (27.897~dB and 0.8384). The AlphaEarth combination improves over standalone RingMo-Embedding, while the OlmoEarth combination yields nearly the same SSIM and slightly lower PSNR. This pattern is consistent with the availability of additional information from independently learned features and possible redundancy with the OlmoEarth-initialized observation encoder. The shared 64-channel conditioning interface allows these gains without increasing the reconstruction input dimension.
\section{Discussion}
\label{sec:discussion}

\subsection{Structured Temporal Representation and Its Scope}

RingMo-Embedding organizes historical Earth observations
into temporally differentiated states, moving beyond the
conventional aggregation of observation histories into
a single undifferentiated feature vector. The state-specific
NDVI analysis provides evidence that the four states
retain complementary information associated with
persistent surface properties, gradual trends, recurrent
variations, and recent changes. This structured
representation is further supported by the forecasting
results. Compared with Galileo, RingMo-Embedding reduces
MAE by 55.33\% on EarthNet2021 IID and 51.40\% on OOD,
demonstrating the predictive utility of the learned
representation beyond conventional semantic recognition.
These findings suggest that explicitly organizing temporal
information provides a useful basis for representing
both surface conditions and their subsequent evolution.

The contribution of individual states nevertheless
depends on the characteristics of surface dynamics
and the temporal support of available observations.
The Fast state provides a measurable benefit for
Sentinel-2 forecasting at 1--30-day horizons, whereas
the incremental predictive contribution of the Periodic
state varies across observation conditions. Moreover,
although acquisition metadata, elapsed-time propagation,
and quality-aware updates enable the framework to
accommodate irregular and incomplete observations,
the prescribed temporal scales still influence the
dynamics that can be represented. In particular,
the finite historical observation window may constrain
the characterization of long-term and interannual
evolution, while the fixed 90-day harmonic prior
provides an intermediate temporal scale rather than
a universal model of surface periodicity. These
considerations motivate future investigation of
adaptive temporal-scale estimation and observation-driven
state transitions to accommodate a broader range of
surface dynamics.

\subsection{Task-Dependent Utility of Temporal States}

The effectiveness of a unified geospatial representation
depends not only on the temporal information it retains
but also on how that information is utilized by
downstream tasks. Our ablation results reveal
complementary contributions from the four temporal
states, particularly in temporal semantic segmentation:
removing any state reduces mIoU on both PASTIS and
DynamicEarthNet-S2. Their contributions to classification,
however, are less uniform. For example, removing the
Fast state increases Macro-F1 on m-BigEarthNet from
64.47\% to 65.11\%, while removing the Periodic state
slightly increases accuracy on BreizhCrops from
79.157\% to 79.34\%. These differences reflect the
interaction between temporal information, observation
conditions, and task-specific requirements. In particular,
the Periodic and Fast states are inactive for single-date
m-BigEarthNet inputs; therefore, the corresponding
performance differences primarily arise from retraining
the remaining branches rather than from removing
active temporal features. The results should thus
not be interpreted as evidence that these states
intrinsically impair classification.

More broadly, retaining temporal information and
translating it into task-specific performance gains
are distinct but related objectives. A general-purpose
geospatial representation must preserve complementary
surface dynamics across diverse applications, even
when individual tasks exploit different subsets of
that information. The current framework provides
a shared structured representation, while the final
embedding does not explicitly optimize state utilization
for each downstream task. Task-conditioned state
selection and adaptive fusion therefore offer promising
directions for improving task-specific information
utilization without sacrificing the reusability of
a unified geospatial representation.

\subsection{Spatial Recoverability and Cross-Resolution Generation}

The reconstruction experiments highlight the importance
of preserving spatially aligned information within
geospatial embeddings. RingMo-Embedding improves
masked-region PSNR by 4.832~dB in 10 m image
reconstruction and 6.304~dB in 0.75-m cross-resolution
reconstruction over the respective strongest baselines.
The qualitative results further show that the embedding
provides useful geographic constraints for reconstructing
heterogeneous surface configurations, including continuous
water boundaries and agricultural parcel structures.
These findings demonstrate that the spatial information
retained by the representation remains useful beyond
its native resolution and can guide reconstruction
at substantially finer spatial scales.

Importantly, this cross-resolution capability should
be understood as improved conditioning for high-resolution
image generation, rather than evidence that the 10 m
embedding intrinsically encodes complete sub-meter
image information. In the 0.75-m reconstruction setting,
the embedding is combined with visible high-resolution
image context and a reconstruction network adapted
using high-resolution imagery. The resulting performance
therefore reflects the complementary contributions
of geographic representation, local image observations,
and the learned generative prior. While SDP strengthens
the preservation of spatially aligned structures
within the embedding, fine-scale texture and geometry
remain dependent on high-resolution observations
and the reconstruction model. This distinction
highlights the difference between retaining spatially
meaningful geographic information and recovering
the full appearance of an image at a finer resolution.
Future work could explore multiresolution representation
learning and generation-oriented pretraining objectives
to improve cross-scale information preservation and
reduce dependence on task-specific high-resolution
adaptation.

Taken together, these findings indicate that temporal
state organization and spatial detail preservation
address complementary requirements of a reusable
geospatial representation. Temporal learning organizes
surface properties and their evolution across observation
times, whereas spatial detail preservation retains
local structures that are important for spatially
detailed prediction and reconstruction. Their
combination provides a unified representation that
supports semantic understanding, temporal forecasting,
and cross-resolution image reconstruction.
\section{Conclusion}
\label{sec:conclusion}

This paper presented RingMo-Embedding, a framework for learning compact Earth-state representations from incomplete multimodal observations. By organizing historical information according to the temporal characteristics of surface evolution and preserving local spatial structure during embedding construction, RingMo-Embedding extends geospatial representations beyond semantic recognition to support dynamic prediction and spatial reconstruction. Related experiments demonstrate the effectiveness of the learned representation, with particularly substantial improvements in future observation forecasting and cross-resolution image reconstruction. The ablation studies establish the value of preserving temporal and spatial information, while exploratory state-specific analyses provide empirical evidence of functional specialization among the learned temporal states. These findings suggest that the effectiveness of geospatial embeddings depends not only on the information they retain but also on how that information is organized to meet the diverse requirements of Earth observation applications.
\bibliographystyle{IEEEtran}
\bibliography{references}
\end{document}